\pdfoutput=1
\documentclass[final,onefignum,onetabnum]{siamonline250211}

\usepackage{amsfonts}
\usepackage{graphicx}
\usepackage{epstopdf}
\usepackage{multirow}
\usepackage{booktabs}
\usepackage{xcolor}
\usepackage{algpseudocode}
\usepackage{float}
\usepackage{placeins}

\ifpdf
  \DeclareGraphicsExtensions{.eps,.pdf,.png,.jpg}
\else
  \DeclareGraphicsExtensions{.eps}
\fi

\newcounter{breakablealgorithm}
\renewcommand{\thebreakablealgorithm}{\thesection.\arabic{breakablealgorithm}}

\newenvironment{breakablealgorithm}[2]
{%
  \par\medskip
  \refstepcounter{breakablealgorithm}%
  \label{#2}%
  \noindent\rule{\linewidth}{0.4pt}\par
  \noindent\textbf{Algorithm~\thebreakablealgorithm}\quad #1\par
  \noindent\rule{\linewidth}{0.4pt}\par
  \begin{algorithmic}[1]
}
{%
  \end{algorithmic}
  \noindent\rule{\linewidth}{0.4pt}
  \par\medskip
}

\usepackage{enumitem}
\setlist[enumerate]{leftmargin=.5in}
\setlist[itemize]{leftmargin=.5in}

\newsiamremark{remark}{Remark}
\newsiamremark{hypothesis}{Hypothesis}
\crefname{hypothesis}{Hypothesis}{Hypotheses}
\newsiamthm{claim}{Claim}
\newsiamremark{fact}{Fact}
\crefname{fact}{Fact}{Facts}

\headers{Spherical Beltrami Tensors}{Zhehao Xu and Lok Ming Lui}
\title{Spherical Beltrami Tensors: A Representation of Spherical Bijections for Map Compression and Cortical Registration\thanks{Supplementary material (Sections SM1--SM4) is provided as an ancillary file (\texttt{supplement.pdf}).\funding{This research is supported by HKRGC GRF (Project ID: 14306723).}}}

\author{Zhehao Xu\thanks{Department of Mathematics, The Chinese University of Hong Kong, Shatin, New Territories, Hong Kong (\email{zhxu@math.cuhk.edu.hk}).}
\and Lok Ming Lui\thanks{Department of Mathematics, The Chinese University of Hong Kong, Shatin, New Territories, Hong Kong (\email{lmlui@math.cuhk.edu.hk}).}
}

\usepackage{amsopn}

\ifpdf
\hypersetup{
  pdftitle={Spherical Beltrami Tensors: A Representation of Spherical Bijections for Map Compression and Cortical Registration},
  pdfauthor={Zhehao Xu and Lok Ming Lui}
}
\fi



\begin{document}

\maketitle

\begin{abstract}
Spherical bijections enable the transfer and comparison of surface measurements on closed genus-zero structures in medical imaging and geometry processing. Compact storage and accurate registration under missing or lesioned surface geometry remain challenging, as manipulating vertex coordinates without geometric constraints can distort local geometry and introduce foldovers.
We propose the spherical Beltrami tensor (SBT), a representation that encodes, on a pair of disk charts, the local geometric distortion of spherical quasiconformal mappings without requiring overlapping coordinate charts.
We prove a one-to-one correspondence between weldable SBT equivalence classes and spherical quasiconformal homeomorphisms up to M\"obius post-composition, and develop welding-based reconstruction algorithms under three-point normalization and multiple soft landmarks.
Building on this representation, we derive a cosine--Fourier spectral compression scheme with perturbation error bounds. For cortical surface registration, we predict SBT fields and soft landmarks from complete or partially observed cortical geometry, which are used to reconstruct a bijective map for parcellation and sulcal landmark transfer.
Experiments on synthetic and cortical surface datasets demonstrate fold-free reconstructions across all compression and registration benchmarks while achieving lower compression error and faster, more accurate cortical registration and anatomical transfer than competing baselines.
\end{abstract}

\begin{keywords}
quasiconformal mapping, conformal welding, spherical map compression, cortical surface registration, multi-atlas parcellation
\end{keywords}

\begin{MSCcodes}
65D18, 68U05, 68U10, 92C55
\end{MSCcodes}
\section{Introduction}
Spherical mappings are ubiquitous in medical imaging and geometry processing, with applications in cortical surface registration, genus-zero parameterization, remeshing, and shape analysis \cite{ren2024sugar,chen2024robust,lyu2024spherical}. Parameterizing closed genus-zero surfaces onto the unit sphere $\mathbb{S}^2$ reduces computing a surface map $h: M \to N$ to finding a spherical self-map $\phi_N \circ h \circ \phi_M^{-1}$ \cite{lyu2024spherical,liao2024convergence}. In computational neuroanatomy, such spherical maps establish a common coordinate system across individuals, determining how cortical morphometry, parcellations, and sulcal landmarks are transferred at the population level \cite{fischl2004automatically,robinson2018multimodal}.

Downstream neuroanatomical workflows demand both compact storage and guaranteed bijectivity. In large-scale cortical cohorts, storing dense target vertex coordinates incurs substantial overhead; conversely, when registering a new subject cortex to transfer anatomical parcellations and sulcal curves, geometry may be partially missing due to focal lesions, surgical cavities, or artifacts \cite{brett2001spatial,andersen2010cost,radwan2021virtual}. 
Direct regression of mapping coordinates or tangent displacement fields may introduce triangle flips, whereas classical spherical diffeomorphic solvers require costly iterative optimization and lack learned distortion priors inside unobserved regions \cite{yeo2010spherical,robinson2018multimodal,cheng2020cortical,zhao2021s3reg}.

Quasiconformal (QC) theory offers a natural distortion variable. On a planar domain, the Beltrami coefficient \(\mu\) records local deviation from conformality, and \(\|\mu\|_\infty<1\) characterizes orientation-preserving QC homeomorphisms up to normalization \cite{ahlfors1960riemann,lehto1973quasiconformal,astala2008elliptic}. However, no single finite complex chart covers \(\mathbb S^2\), and enforcing transition compatibility across overlapping charts is numerically cumbersome under spectral truncation or neural prediction.

To overcome these obstacles, we introduce the \emph{spherical Beltrami tensor} (SBT), which encodes spherical QC distortion on two non-overlapping disk charts partitioned along a Jordan curve and reconstructs a global spherical mapping via conformal welding. We prove that equivalence classes of weldable SBTs correspond bijectively to spherical QC self-homeomorphisms modulo M\"obius post-composition, develop a three-point least-squares QC (LSQC)--welding reconstruction algorithm, and establish existence, stability, and numerical solvers for a variational soft-landmark formulation when multiple correspondences are supplied.

A key advantage of the SBT representation and our reconstruction algorithms is that local distortion can be freely manipulated: as long as the modified SBT remains admissible, our solver recovers a corresponding spherical QC homeomorphism. Up to M\"obius normalization, an admissible SBT is thus equivalent to the mapping itself, providing a unified perspective for extracting compact map information and learning deformation priors, which we demonstrate in spherical map compression and cortical surface registration with partial information.

The main contributions of this paper are:
\begin{enumerate}
    \item We introduce SBTs on two disk charts without overlap compatibility constraints, proving a one-to-one correspondence between weldable SBT equivalence classes and spherical QC homeomorphisms modulo M\"obius post-composition.
    \item We develop three-point and variational soft-landmark LSQC--welding reconstruction algorithms and establish existence and perturbation stability of minimizers.
    \item We apply SBTs to map compression via a latent cosine--Fourier expansion with truncation error bounds, and to cortical surface registration by initializing a global M\"obius alignment and predicting an admissible SBT field with soft landmarks for anatomical parcellation and sulcal transfer under complete or partially missing geometry. Experiments on synthetic and cortical surface datasets \cite{weiner2010alzheimer,marcus2010open,landman2011multi,klein2012101} demonstrate fold-free reconstructions across all compression and registration benchmarks, with lower compression error and faster, more accurate registration and anatomical transfer than existing baselines \cite{yeo2010spherical,robinson2018multimodal,zhao2021s3reg,zhao2019spherical}.
\end{enumerate}

\section{Related Work}

\subsection{Quasiconformal and Beltrami-based map representations}

Quasiconformal theory characterizes planar and surface distortion via the Beltrami coefficient \cite{ahlfors2006lectures,lehto1973quasiconformal,astala2008elliptic}, motivating variational solvers such as Beltrami holomorphic flow and Teichm\"uller maps \cite{lui2012optimization,lui2014teichmuller,lam2014landmark,qiu2019computing}, as well as diffeomorphism inpainting \cite{wong2011parallelizable} and texture or video compression \cite{lui2013texture}. On $\mathbb S^2$, however, covering the surface requires multiple charts whose coefficients satisfy overlap transition laws. Soft seam penalties on two charts \cite{xu2026twochart} neither enforce exact closure nor yield a self-contained map representation, whereas weldable SBTs encode distortion on two non-overlapping disk charts and recover consistent boundary traces via conformal welding.

\subsection{Conformal welding and multi-chart boundary compatibility}

Conformal welding glues the unit disk's interior and exterior along an orientation-preserving quasisymmetric boundary homeomorphism to produce a welded Jordan curve \cite{ahlfors2006lectures, lehto1973quasiconformal}. Zipper methods \cite{marshall2007convergence}, Koebe iterations, and boundary-integral solvers \cite{marshall2012conformal, nasser2013fast} handle simply or multiply connected domains, underpinning planar shape fingerprints \cite{sharon20062d} and harmonic or partial-welding parameterizations \cite{lin2022harmonic,choi2020parallelizable, zhu2022partialwelding}. In our framework, conformal post-compositions preserve fixed local Beltrami coefficients while welding determines the shared image boundary joining both charts.

\subsection{Spectral map representations}

Spectral methods compress or analyze correspondences in truncated bases: functional maps discretize pullback operators in Laplace--Beltrami eigenbases \cite{ovsjanikov2012functional}, product-manifold models use spectral densities \cite{rodola2019functional}, and spherical harmonics expand genus-zero signals and coordinates \cite{brechbuhler1995parametrization,gerig2001shape,gorski2005healpix}. However, truncating coordinate expansions can fold triangles under large deformations, and truncated functional maps or spectral densities lack pointwise bijectivity. Instead, an invertible radial map transforms bounded SBT coefficients ($\|\mu\|_\infty<1$) onto $\mathbb C$ prior to truncation and maps back into $\mathbb D$, ensuring admissible Beltrami coefficient and a spherical QC homeomorphism with error bounds.

\subsection{Cortical surface registration, lesion masking, and multi-atlas parcellation}

Cortical registration aligns sulcal depth and curvature to a spherical template \cite{fischl1999high,fischl2012freesurfer} via Spherical Demons \cite{yeo2010spherical} or Multimodal Surface Matching (MSM) \cite{robinson2014msm,robinson2018multimodal}. Under focal lesions or resection, standard registration and parcellation degrade \cite{andersen2010cost,radwan2021virtual}. Cost-function masking \cite{brett2001spatial,andersen2010cost} matches only observed cortex without priors inside missing regions via slow optimization, and lesion filling \cite{nachev2008enantiomorphic,radwan2021virtual} is similarly slow. Deep spherical networks accelerate registration \cite{cheng2020cortical,zhao2021s3reg,suliman2022deep,ren2024sugar} or direct parcellation \cite{zhao2019spherical,parvathaneni2019cortical}, yet unconstrained displacements can fold meshes across missing regions and direct segmentation degrades without local features. In contrast, our method predicts admissible SBTs and soft landmarks on $\mathbb S^2$ to output fold-free QC homeomorphisms for multi-atlas parcellation and sulcal transfer \cite{fischl2004automatically,wang2012multi,klein2012101,klein2017mindboggling}.

\section{Spherical Beltrami tensors and continuous reconstruction}
\label{sec: main result}
We identify \(\mathbb S^2\) with the Riemann sphere
\(\widehat{\mathbb C}=\mathbb C\cup\{\infty\}\).
For a planar quasiconformal map \(f\), its Beltrami coefficient satisfies
\(f_{\bar z}=\mu_f f_z\), where
\(f_z=(f_x-if_y)/2\), \(f_{\bar z}=(f_x+if_y)/2\), and
\(\|\mu_f\|_\infty<1\). Its pointwise dilation is
\(K_f=(1+|\mu_f|)/(1-|\mu_f|)\).
Conformal post-composition preserves this coefficient, and the measurable
Riemann mapping theorem determines a spherical solution up to M\"obius
post-composition \cite{ahlfors2006lectures}.
Supplementary Section~\ref{supp:mathematical-background} records the
standard quasiconformal and welding results used below.

\subsection{Spherical Beltrami tensors}
\label{subsec: weldable cut disk beltrami tensor}
We introduce the spherical Beltrami tensor (SBT), a representation on a pair
of disk charts adapted to conformal-welding reconstruction.  It replaces
coefficient compatibility on an overlapping atlas by a boundary
identification along a cut.

Write \(\mathbb D^+=\{z\in\mathbb C:|z|<1\}\),
\(\mathbb D^-=\widehat{\mathbb C}\setminus\overline{\mathbb D^+}\),
and \(S^1=\partial\mathbb D^\pm\).
Let \(\Gamma\subset \widehat{\mathbb C}\) be a Jordan curve separating the
Riemann sphere into two Jordan domains,
\[
    \widehat{\mathbb C}\setminus \Gamma = \Omega^+\cup\Omega^- .
\]
We assume that \(\Gamma\) has zero two-dimensional spherical measure. In
particular, this assumption is satisfied when \(\Gamma\) is a quasicircle. Let
\[
    \phi^+:\mathbb D^+\to \Omega^+,
    \qquad
    \phi^-:\mathbb D^-\to \Omega^-
\]
be conformal parametrizations. By Carathéodory's theorem, the maps
\(\phi^\pm\) extend homeomorphically to the boundary.

\begin{definition}[Spherical Beltrami tensor]
A \emph{spherical Beltrami tensor} (SBT) associated with the cut
\(\Gamma\) is a tuple
\[
    \mathcal B
    =
    (\Gamma,\phi^+,\phi^-;\nu^+,\nu^-),
\]
where
\[
    \nu^\pm\in L^\infty(\mathbb D^\pm),
    \qquad
    \max\{\|\nu^+\|_\infty,\|\nu^-\|_\infty\}<1.
\]
\end{definition}

The conformal parametrizations induce a source-side boundary identification
\[
    \tau_\Gamma
    :=
    (\phi^-)^{-1}\circ \phi^+\big|_{S^1}:S^1\to S^1.
\]
The map \(\tau_\Gamma\) records which boundary points of the two disk charts
represent the same source point on \(\Gamma\). It is determined by the chosen
cut and conformal disk parametrizations. 
Let
\(
    \psi^\pm := (\phi^\pm)^{-1}:\Omega^\pm\to \mathbb D^\pm.
\)

\begin{definition}[Beltrami differential induced by an SBT]
The global Beltrami differential \(\mu_{\mathcal B}\) induced by
\(\mathcal B\) is the differential whose coefficient in the conformal
coordinate \(\psi^\pm\) is \(\nu^\pm\).  Equivalently, if \(w\) is another
conformal coordinate on a subdomain of \(\Omega^\pm\) and
\(z=\psi^\pm\circ w^{-1}\), then
\[
    (\mu_{\mathcal B})_w(w)
    =
    \nu^\pm(z(w))
    \frac{\overline{z_w(w)}}{z_w(w)}.
\]
Its value on \(\Gamma\) may be assigned arbitrarily because \(\Gamma\) has
zero area.  Thus
\[
    \|\mu_{\mathcal B}\|_\infty
    =\max\{\|\nu^+\|_\infty,\|\nu^-\|_\infty\}<1.
\]
\end{definition}

We now associate a boundary welding map to an SBT.
\begin{definition}[Admissible local solutions]
Let
\(
    \mathcal B=(\Gamma,\phi^+,\phi^-;\nu^+,\nu^-)
\)
be an SBT. An admissible pair of local solutions for
\(\mathcal B\) is a pair of quasiconformal homeomorphisms
\(
    G^\pm:\mathbb D^\pm\to U^\pm
\)
onto Jordan domains \(U^\pm\), with homeomorphic boundary extensions, such
that
\[
    (G^\pm)_{\bar z}=\nu^\pm (G^\pm)_z
    \qquad \text{a.e. on } \mathbb D^\pm.
\]
\end{definition}

The source-side boundary
identification \(\tau_\Gamma\) induces an image-side boundary correspondence
\(
    h_{\partial U}:\partial U^+\to \partial U^-
\)
by
\[
    h_{\partial U}\big(G^+(\zeta)\big)
    =
    G^-(\tau_\Gamma(\zeta)),
    \qquad \zeta\in S^1.
\]
Let
\(
    \rho^\pm:\mathbb D^\pm\to U^\pm, 
\)
be conformal maps with homeomorphic boundary extensions. Define the induced
circle map
\[
    h_{\mathcal B}
    =
    (\rho^-)^{-1}\circ h_{\partial U}\circ \rho^+
    :S^1\to S^1.
\]

\begin{samepage}
\begin{definition}[Weldable spherical Beltrami tensor]
An SBT \(\mathcal B\) is called weldable if there exists
an admissible pair of local solutions \(G^\pm\) such that the induced
image-side circle correspondence \(h_{\mathcal B}\) is quasisymmetric.
Specifically, let \(H:\mathbb R\to\mathbb R\) be a lift satisfying
\(h_{\mathcal B}(e^{i\theta})=e^{iH(\theta)}\) and
\(H(\theta+2\pi)=H(\theta)+2\pi\).
Quasisymmetry means that there exists a constant \(k\ge1\) such that
\[
    \frac1k
    \le
    \frac{H(\theta+t)-H(\theta)}{H(\theta)-H(\theta-t)}
    \le k
\]
for all \(\theta\in\mathbb R\) and \(0<t<\pi\).
\end{definition}
\end{samepage}

\begin{figure}[t]
    \centering
    \includegraphics[width=\textwidth]{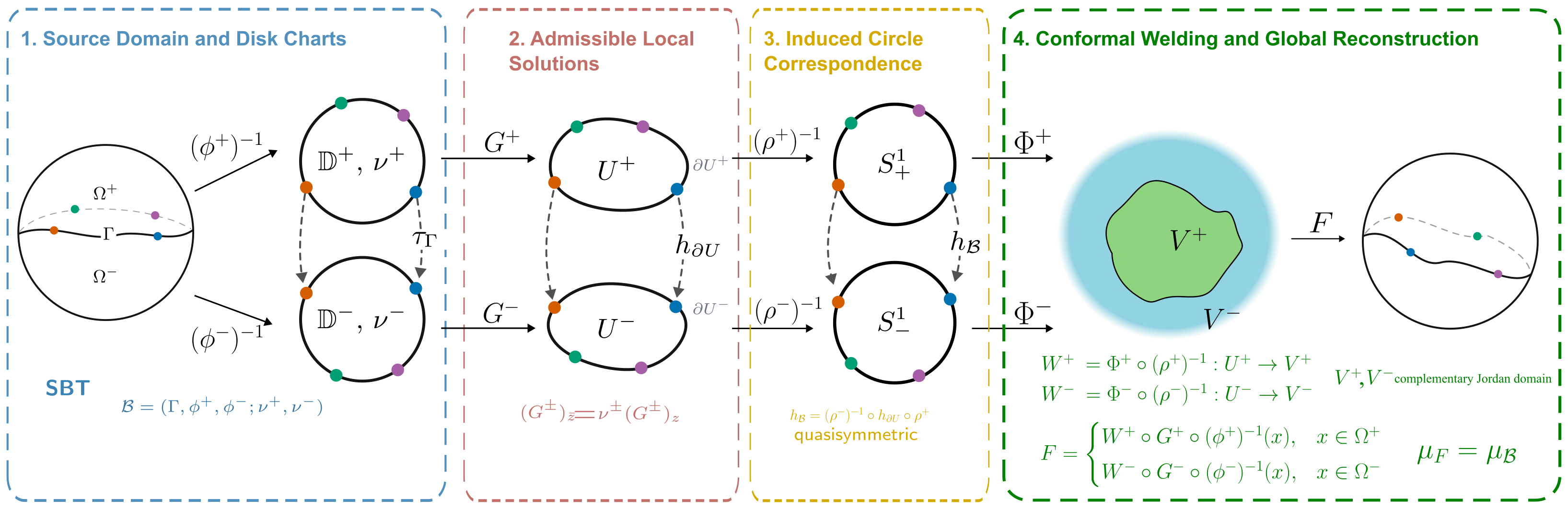}
    \caption{Overview of the SBT concept and weldable condition.  A cut
    sphere is represented by two conformal disk charts carrying the
    coefficients \(\nu^\pm\).  Admissible local solutions induce an
    image-side boundary correspondence, which is transferred by Riemann maps
    to the circle correspondence \(h_{\mathcal B}:S^1\to S^1\).  When this
    correspondence is quasisymmetric, conformal welding produces
    complementary image domains and a global spherical quasiconformal
    homeomorphism whose chartwise Beltrami coefficients agree with the SBT.}
    \label{fig:sbt-concepts}
\end{figure}

Figure~\ref{fig:sbt-concepts} summarizes the construction up to this point.
The first panel records the source-side cut and its two disk charts; the next
two panels show how an admissible pair \(G^\pm\) induces the boundary
correspondence \(h_{\partial U}\) and, after uniformization by
\(\rho^\pm\), the circle map \(h_{\mathcal B}\). 

Weldability is independent of the admissible local solutions and the
Riemann maps used to define \(h_{\mathcal B}\); see Supplementary
Sections~\ref{supp:proof-local-independence} and
\ref{supp:proof-disk-automorphisms}.

\subsubsection{Correspondence of weldable SBT with spherical quasiconformal maps}
The previous definition imposes quasisymmetry on the image-side welding map.
As illustrated by the third and fourth panels of
Figure~\ref{fig:sbt-concepts}, this circle correspondence is the datum to be
welded in order to obtain a global map.  The following result shows that the
required quasisymmetry is automatically satisfied under a natural and common assumption on the cut.

A quasicircle is the image of \(S^1\) under a global quasiconformal
homeomorphism; a Jordan domain bounded by a quasicircle is called a quasidisk.
We use the following two standard facts from quasiconformal mapping theory.

\begin{lemma}[Quasisymmetric extension theorem]
\label{lem:quasisymmetric-extension}
Every quasisymmetric homeomorphism of \(S^1\) admits a quasiconformal
extension to \(\mathbb D^+\). Equivalently, after identifying \(S^1\) with
the extended real line by a M\"obius map, every quasisymmetric boundary
homeomorphism admits a quasiconformal extension to the corresponding disk
or half-plane.
\end{lemma}

\begin{samepage}
\begin{lemma}[Global quasiconformal maps are quasisymmetric]
\label{lem:global-qc-quasisymmetric}
A quasiconformal homeomorphism
\(F:\widehat{\mathbb C}\to\widehat{\mathbb C}\) is quasisymmetric in the
spherical metric. Its restriction to any subset is quasisymmetric in the
induced metric.
\end{lemma}
\end{samepage}

These facts give the following extension property used in the welding argument.
\begin{lemma}[Riemann maps of quasidisks have quasiconformal extensions]
\label{lem:quasidisk-riemann-extension}
Let \(\Omega\subset\widehat{\mathbb C}\) be a quasidisk and
\(\rho:\mathbb D^+\to\Omega\) a conformal map. Then \(\rho\) extends to a
quasiconformal homeomorphism of \(\widehat{\mathbb C}\).
\end{lemma}

\begin{proof}
See Supplementary Section~\ref{supp:proof-riemann-extension}.
\end{proof}

The quasicircle--welding equivalence in Supplementary
Section~\ref{supp:auxiliary-welding},
together with these lemmas, gives the following result.

\begin{proposition}[Quasicircle cuts give weldable tensors] \label{proposition: quasicircle cuts give weldable tensors}
Let
\(
    \mathcal B=(\Gamma,\phi^+,\phi^-;\nu^+,\nu^-)
\)
be an SBT. Assume that \(\Gamma\) is a quasicircle and
\(
    \max\{\|\nu^+\|_\infty,\|\nu^-\|_\infty\}<1.
\)
Then \(\mathcal B\) is weldable.
\end{proposition}

\begin{proof}
See Supplementary Section~\ref{supp:proof-quasicircle-cuts}.
\end{proof}

The quasicircle assumption is readily satisfied in practice. In fact, choosing \(\Gamma\) as the equator or any smooth simple closed curve on the sphere guarantees weldability for every pair of coefficients satisfying \(\max\{\|\nu^+\|_\infty,\|\nu^-\|_\infty\}<1\).

Different cut loops or disk parametrizations may represent the same global
Beltrami differential.  We therefore introduce the following equivalence
relation before stating the correspondence result.
\begin{definition}[Equivalence of spherical Beltrami tensors]
Let
\(
    \mathcal B_1
    =
    (\Gamma_1,\phi_1^+,\phi_1^-;\nu_1^+,\nu_1^-)
\)
and
\(
    \mathcal B_2
    =
    (\Gamma_2,\phi_2^+,\phi_2^-;\nu_2^+,\nu_2^-)
\)
be two SBTs. We write
\(
    \mathcal B_1\sim \mathcal B_2
\)
if their induced global Beltrami differentials agree almost everywhere:
\[
    \mu_{\mathcal B_1}
    =
    \mu_{\mathcal B_2}
    \qquad \text{a.e. on } \widehat{\mathbb C}.
\]
\end{definition}

Let \(\mathfrak W\) denote the set of weldable SBTs.

\begin{theorem}[Correspondence with spherical quasiconformal maps]
\label{thm:sbt-qc-correspondence}
The quotient space
\(
    \mathfrak W/\sim
\)
is in one-to-one correspondence with quasiconformal self-homeomorphisms of
\(\widehat{\mathbb C}\) modulo post-composition by Möbius transformations.
More precisely, each equivalence class \([\mathcal B]\in \mathfrak W/\sim\)
determines a unique spherical quasiconformal map up to post-composition by a
Möbius transformation, and every spherical quasiconformal map arises in this
way.
\end{theorem}

\begin{proof}
See Supplementary Section~\ref{supp:proof-sbt-correspondence}.
\end{proof}

For a weldable SBT, the corresponding quasiconformal homeomorphism can be obtained by
conformal welding as follows.
\begin{theorem}[Welding reconstruction of a weldable tensor]
\label{thm:welding-reconstruction}
Let
\(
    \mathcal B=(\Gamma,\phi^+,\phi^-;\nu^+,\nu^-)
\)
be a weldable SBT. Let
\(
    G^\pm:\mathbb D^\pm\to U^\pm
\)
be local quasiconformal solutions of
\(
    (G^\pm)_{\bar z}=\nu^\pm(G^\pm)_z.
\)
Let \(h_{\mathcal B}:S^1\to S^1\) be the induced image-side circle
correspondence. Then conformal welding produces conformal maps
\[
    \Phi^+:\mathbb D^+\to V^+,
    \qquad
    \Phi^-:\mathbb D^-\to V^-,
\]
where \(V^+\) and \(V^-\) are complementary Jordan domains in
\(\widehat{\mathbb C}\), such that
\[
    \Phi^+(\xi)=\Phi^-(h_{\mathcal B}(\xi)),
    \qquad \xi\in S^1.
\]
Equivalently, defining
\[
    W^+ := \Phi^+\circ(\rho^+)^{-1}:U^+\to V^+,
    \qquad
    W^- := \Phi^-\circ(\rho^-)^{-1}:U^-\to V^-,
\]
one has
\[
    W^+(G^+(\zeta))
    =
    W^-(G^-(\tau_\Gamma(\zeta))),
    \qquad \zeta\in S^1.
\]
Consequently, the map
\[
    F(x)=
    \begin{cases}
    W^+\circ G^+\circ(\phi^+)^{-1}(x),
    & x\in \Omega^+,\\[4pt]
    W^-\circ G^-\circ(\phi^-)^{-1}(x),
    & x\in \Omega^-,
    \end{cases}
\]
is a global quasiconformal homeomorphism of \(\widehat{\mathbb C}\) whose
Beltrami differential is \(\mu_{\mathcal B}\).
\end{theorem}

\begin{proof}
See Supplementary Section~\ref{supp:proof-welding-reconstruction}.
\end{proof}

The last panel of Figure~\ref{fig:sbt-concepts} illustrates this construction.

\subsection{Reconstruction of homeomorphisms in the hard and soft-landmark constrained problems}
\label{subsec:continuous-sbt-reconstruction}

We next consider two continuous reconstruction problems for a prescribed SBT. The first uses three exact landmark pairs to select one map from the M\"obius equivalence class, while the second treats a larger set of landmark pairs as soft constraints.

\subsubsection{Three-point normalized reconstruction}
Let \(p_1,p_2,p_3\in\mathbb S^2\) and
\(q_1,q_2,q_3\in\mathbb S^2\) be ordered triples of distinct points.  For a
Beltrami differential \(\mu\) with \(\|\mu\|_\infty<1\), the normalized
reconstruction problem is
\begin{equation}
\label{problem:normalized-sbt-reconstruction}
\text{find }F:\mathbb S^2\to\mathbb S^2
\quad\text{such that}\quad
\mu_F=\mu\ \text{ a.e.},
\qquad F(p_i)=q_i,\quad i=1,2,3.
\end{equation}

\begin{corollary}[Normalized SBT reconstruction]
\label{cor:normalized-sbt-reconstruction}
Let \(\mathcal B\) be a weldable SBT, and let
\(p_1,p_2,p_3\) and \(q_1,q_2,q_3\) be ordered triples of distinct points
on \(\mathbb S^2\).  There is a unique quasiconformal homeomorphism \(F\)
that solves Problem~\ref{problem:normalized-sbt-reconstruction} with
\(\mu=\mu_{\mathcal B}\).  It is obtained by the welding construction,
followed by the unique M\"obius post-composition satisfying
\(F(p_i)=q_i\), \(i=1,2,3\).
\end{corollary}

Its numerical implementation is given in
Section~\ref{subsec: qc map with welding algorithm}.

\subsubsection{Soft-landmark reconstruction}
When more than three landmark pairs are available, the prescribed data may be incompatible with an exact normalized solution.  We therefore formulate the soft-constraint variant of the SBT.

Let \(\mathcal B=(\Gamma,\phi^+,\phi^-;\nu^+,\nu^-)\) be an SBT with cut \(\Gamma\) and continuous homeomorphic chart extensions \(\phi^\pm:\overline{\mathbb D^\pm}\to\overline{\Omega^\pm}\). On the target sphere, let \(\chi^\pm:\mathbb S^2\setminus\{P^\pm\}\to\mathbb C\) denote standard stereographic projections from poles \(P^\pm\in\mathbb S^2\) (defined for each \(P^s\in\mathbb S^2\) by composing a spherical rotation carrying \(P^s\) to the north pole with north-pole stereographic projection). For a spherical homeomorphism $f$, when \(P^\pm\notin f(\overline{\Omega^\pm})\), we write \(G_f^\pm=\chi^\pm\circ f\circ\phi^\pm=u_f^\pm+iv_f^\pm\). For \(K\ge 1\), let \(\mathcal A_K\) be the set of orientation-preserving \(K\)-quasiconformal self-homeomorphisms of \(\mathbb S^2\), and define the pole-avoiding open domain
\begin{equation}
\label{eq:chart-admissible-class}
 \mathcal A_K^\circ
 =\left\{f\in\mathcal A_K : P^+\notin f(\overline{\Omega^+}),\ P^-\notin f(\overline{\Omega^-})\right\}.
\end{equation}
Under the uniform spherical metric
\(d_\infty(f,g):=\sup_{x\in\mathbb S^2}d_{\mathbb S^2}(f(x),g(x))\),
compactness of \(\overline{\Omega^\pm}\) implies that \(\mathcal A_K^\circ\)
is open in \(\mathcal A_K\) and that every \(f\in\mathcal A_K^\circ\) satisfies
\(\|G_f^\pm\|_{L^\infty(\mathbb D^\pm)}<\infty\).

The Beltrami equation also gives a least-squares functional used in numerical
reconstruction.  Let \(f=u+iv\in W^{1,2}_{\mathrm{loc}}(\Omega;\mathbb C)\), where
\(\Omega\subset\mathbb C\), and write \(\mu=\rho+i\tau\).  Define
\[
 P_\mu
 =
 \frac{1}{\sqrt{1-|\mu|^2}}
 \begin{pmatrix}
 1-\rho&-\tau\\
 -\tau&1+\rho
 \end{pmatrix},
 \qquad
 J=
 \begin{pmatrix}
 0&-1\\
 1&0
 \end{pmatrix}.
\]

\begin{definition}[Continuous weighted LSQC energy]
\label{def:continuous-planar-lsqc}
For \(\mu\in L^\infty(\Omega)\), \(\|\mu\|_\infty<1\), the weighted
least-squares quasiconformal energy is
\begin{equation}
\label{eq:continuous-weighted-lsqc}
 E_{\mathrm{LSQC}}(u,v;\mu,\Omega)
 := \frac12\int_\Omega |P_\mu\nabla u+JP_\mu\nabla v|^2\,dx\,dy
 = 2\int_\Omega \frac{|f_{\bar z}-\mu f_z|^2}{1-|\mu|^2}\,dx\,dy.
\end{equation}
\end{definition}

The energy vanishes precisely when
\(f_{\bar z}=\mu f_z\) almost everywhere, and its discretization is detailed in
Section~\ref{sec:discrete-sbt-reconstruction}.

For brevity, write
\(
 E_{\nu}^{\mathrm{pl}}(G;D)
 :=E_{\mathrm{LSQC}}(\operatorname{Re}G,\operatorname{Im}G;\nu,D)
\) and define the chartwise SBT energy
\begin{equation}
\label{eq:continuous-chartwise-sbt-energy}
 E_{\mathcal B}^{\mathrm{ch}}(G_f^+,G_f^-)
 =
 E_{\nu^+}^{\mathrm{pl}}(G_f^+;\mathbb{D}^+)
 +
 E_{\nu^-}^{\mathrm{pl}}(G_f^-;\mathbb{D}^-).
\end{equation}
Let \(\{(\gamma_j^s,r_j^s,\lambda_j^s)\}_{j=1}^{m_s}\) (\(s\in\{+,-\}\)) denote
the soft-landmark observations assigned to the two charts, where
\(\gamma_j^s\in\overline{\Omega^s}\) is the source landmark location on
\(\mathbb S^2\) (any landmark lying on the shared cut \(\Gamma\) is assigned to
one chart so it is counted once), \(r_j^s\in\mathbb S^2\setminus\{P^s\}\) is its
prescribed target location avoiding the projection pole \(P^s\), and
\(\lambda_j^s>0\) is its landmark weight. Setting \(a_j^s=(\phi^s)^{-1}(\gamma_j^s)\) and \(b_j^s=\chi^s(r_j^s)\), we define
\begin{equation}
\label{problem:continuous-chartwise-soft}
 \mathcal J_{\mathcal B}^{\mathrm{ch}}(f)
 =E_{\mathcal B}^{\mathrm{ch}}(G_f^+,G_f^-)
 +\frac12\sum_{s\in\{+,-\}}\sum_{j=1}^{m_s}
 \lambda_j^s|G_f^s(a_j^s)-b_j^s|^2,
 \qquad f\in\mathcal A_K^\circ.
\end{equation}
Existence follows from lower semicontinuity and compactness on separated pole-avoiding sublevel sets (Supplementary Sections~\ref{supp:proof-chartwise-lsc}--\ref{supp:proof-chartwise-existence}).

\begin{theorem}[Existence and consistency of soft-landmark minimizers]
\label{thm:chartwise-soft-minimizer}
Fix \(K\ge 1\), let \(\mathcal B=(\Gamma,\phi^+,\phi^-;\nu^+,\nu^-)\) be an SBT,
and let \(\mathcal J_{\mathcal B}^{\mathrm{ch}}\) be defined on
\(\mathcal A_K^\circ\) by \eqref{problem:continuous-chartwise-soft}.
\begin{enumerate}
\item[\textup{(i)}] \emph{(Existence.)}
Suppose that the landmark set contains three landmark pairs
\((\gamma_m,r_m)_{m=1}^3\) with weights \(\lambda_1,\lambda_2,\lambda_3\) and distinct source points
\(\gamma_1\in\Omega^+\), \(\gamma_2\in\Omega^-\), \(\gamma_3\in\mathbb S^2\)
and distinct target points \(r_1,r_2,r_3\in\mathbb S^2\), and choose target
projection poles \(P^-=r_1\) and \(P^+=r_2\) (with the remaining landmark
targets avoiding their assigned chart poles as in
\eqref{problem:continuous-chartwise-soft}). With the remaining landmark weights
fixed, there exists \(\lambda_0>0\) such that for any weights
\(\lambda_1,\lambda_2,\lambda_3\ge\lambda_0\), \(\mathcal J_{\mathcal B}^{\mathrm{ch}}\)
attains a global minimum on \(\mathcal A_K^\circ\), and letting \(\mathcal M\)
be the set of global minimizers on \(\mathcal A_K^\circ\), we have
\(\sup_{f_\ast\in\mathcal M}\|G_{f_\ast}^\pm\|_{L^\infty(\mathbb D^\pm)}<\infty\).
\item[\textup{(ii)}] \emph{(Exact consistency with three-point reconstruction.)}
For any poles \(P^\pm\) and positive weights \(\lambda_j^s>0\), if there exists
\(F_\ast\in\mathcal A_K^\circ\) satisfying \(\mu_{F_\ast}=\mu_{\mathcal B}\)
a.e.\ on \(\mathbb S^2\) and \(F_\ast(\gamma_j^s)=r_j^s\) for all
\(s\in\{+,-\}\) and \(1\le j\le m_s\), with at least three distinct source
points among \(\{\gamma_j^s\}\), then \(F_\ast\) is the unique global minimizer
on \(\mathcal A_K^\circ\) with \(\mathcal J_{\mathcal B}^{\mathrm{ch}}(F_\ast)=0\),
coinciding with Corollary~\ref{cor:normalized-sbt-reconstruction} when
\(\mathcal B\) is weldable.
\end{enumerate}
\end{theorem}

\begin{proof}
See Supplementary Section~\ref{supp:proof-chartwise-existence}.
\end{proof}

As shown therein, for fixed geometry and remaining landmark data, whenever the
minimum three-point interpolating residual energy \(E_{\mathrm{res}}\) is
positive, \(\lambda_0\) may be chosen proportional to \(E_{\mathrm{res}}\)
(while if \(E_{\mathrm{res}}=0\), exact interpolation attains zero energy and any
positive weights suffice), so smaller weights suffice as the SBT and landmarks
approach compatibility.

\section{Discrete SBT reconstruction}
\label{sec:discrete-sbt-reconstruction}

We now discretize the two reconstruction problems of
Section~\ref{subsec:continuous-sbt-reconstruction}.  Both algorithms use the
same chartwise weighted LSQC discretization and numerical welding step; they
differ in whether the landmarks are imposed exactly as a three-point
normalization or included as weighted observations.

\subsection{Discrete normalized reconstruction}
\label{subsec: qc map with welding algorithm}

We now discretize the construction above on a triangulated sphere cut along
\(\Gamma\).  The two cut components are represented by planar triangular
meshes \(\Omega^\pm_h\), and the SBT coefficients are taken to be constant on
each face.  The reconstruction uses two pairs of weighted LSQC solves.  The
first pair determines boundary traces from the local coefficient data; a
numerical welding step maps these traces to a common seam; and the second pair
uses that seam as a Dirichlet boundary condition.

Let \(\mathcal T=(V,F)\) be either planar chart mesh.  For a face
\(T=[i,j,k]\), let \(\varphi_{i,T},\varphi_{j,T},\varphi_{k,T}\) be its
barycentric basis functions and let \(\nu_T\) be the facewise coefficient.
For the piecewise-linear map \(f_h=u_h+iv_h\), set
\[
 \nabla_Tu_h=\sum_{\ell\in\{i,j,k\}}u_\ell\nabla\varphi_{\ell,T},
 \qquad
 \nabla_Tv_h=\sum_{\ell\in\{i,j,k\}}v_\ell\nabla\varphi_{\ell,T},
\]
and stack the two-component face residuals
\[
 r_T(U)=|T|^{1/2}
 \bigl(P_{\nu_T}\nabla_Tu_h+JP_{\nu_T}\nabla_Tv_h\bigr),
 \qquad
 U=(u_1,\ldots,u_{|V|},v_1,\ldots,v_{|V|})^T,
\]
into a matrix \(A_\nu\).  The discrete energy is therefore
\begin{equation}
 \label{eq:discrete-lsqc-energy}
 E_{\mathrm{LSQC},h}(U;\nu,\mathcal T)
 =\frac12\sum_{T\in F}|r_T(U)|^2
 =\frac12\|A_\nu U\|_2^2.
\end{equation}
Because the gradients and coefficients are constant on each face,
\eqref{eq:discrete-lsqc-energy} is the exact piecewise-linear restriction of
Definition~\ref{def:continuous-planar-lsqc}.  After prescribed vertex values
are eliminated, write \(U=(U_I,U_P)\) and
\(A_\nu=(A_\nu^I,A_\nu^P)\), where \(U_P\) contains the prescribed values.
The free variables satisfy
\begin{equation}
 \label{eq:hard-lsqc-normal-equation}
 (A_\nu^I)^TA_\nu^I U_I
 =-(A_\nu^I)^TA_\nu^P U_P.
\end{equation}
Our former work~\cite{xu2026sbnopt} proves that the reduced
matrix has full column rank whenever the two normalization vertices form an edge, and
that for any fixed pair of distinct vertices rank failure occurs only on a
measure-zero algebraic subset of admissible facewise coefficients.  We use the
latter result for the nonadjacent farthest-point normalization selected below.

For the first pair of solves, choose two distinct boundary vertices
\(\xi_1^\pm,\xi_2^\pm\) in each chart and prescribe two distinct planar
values.  Writing \(U_{f_h}\) for the vertex-coordinate vector of a
piecewise-linear map \(f_h\), we compute
\[
 u_0^\pm
 =\arg\min_{f_h} E_{\mathrm{LSQC},h}
 (U_{f_h};\nu_h^\pm,\Omega_h^\pm)
 \quad\text{subject to}\quad
 f_h(\xi_k^\pm)=b_k^\pm,\qquad k=1,2.
\]
The farthest boundary pair is used only to fix the similarity freedom of the LSQC solution.

Let \(\gamma_1,\ldots,\gamma_m\) be the ordered vertices of the cut.  The
first-stage maps produce boundary samples
\(s_i^\pm=u_0^\pm(\gamma_i)\).  We approximate the conformal welding maps in
Theorem~\ref{thm:welding-reconstruction} by a zipper-type geodesic welding
procedure \cite{marshall2007convergence}.  It successively composes elementary
conformal maps to send corresponding boundary samples to a common seam and
returns welded traces \(\widetilde s_i^\pm\).

Our implementation uses the stereographic charts
\[
 \pi_S(x,y,z)=\frac{x-iy}{1+z},
 \qquad
 \pi_N(x,y,z)=\frac{x+iy}{1-z}.
\]
Their transition map is \(\pi_S\circ\pi_N^{-1}(z)=1/z\); hence corresponding
welded boundary values satisfy
\(
\widetilde s_i^+=\frac{1}{\widetilde s_i^-}.
\)
The second pair of solves uses these aligned values as boundary conditions:
\[
 \widetilde u^\pm
 =\arg\min_{f_h} E_{\mathrm{LSQC},h}
 (U_{f_h};\nu_h^\pm,\Omega_h^\pm)
 \quad\text{subject to}\quad
 f_h|_{\partial\Omega_h^\pm}=\widetilde s^\pm.
\]
After mapping \(\widetilde u^\pm\) back to the sphere, the common boundary
values permit the two pieces to be assembled into a spherical map \(F_h\).
Finally, the unique M\"obius transformation \(M\) satisfying
\(M(F_h(p_i))=q_i\), \(i=1,2,3\), gives the normalized reconstruction
\(M\circ F_h\).  

\begin{breakablealgorithm}
{Normalized two-chart welding reconstruction}
{alg:welding-reconstruction}

\Require Two planar chart meshes \(\Omega_h^\pm\) separated by the ordered
cut \(\Gamma\); facewise coefficients \(\nu_h^\pm\); three-point
normalization \(F(p_i)=q_i\), \(i=1,2,3\).
\Ensure A normalized spherical reconstruction \(F_h\).

\State Choose two distinct normalization vertices in each chart and solve the first
pair of weighted LSQC problems.
\State Extract the ordered boundary traces
\(s^\pm=u_0^\pm|_{\partial\Omega_h^\pm}\).
\State Compute compatible traces
\[
 (\widetilde s^+,\widetilde s^-)
 =\operatorname{ZipperWeld}(s^+,s^-).
\]
\State Solve the second pair of weighted LSQC problems with
\(\widetilde s^\pm\) as hard boundary data.
\State Project the two chart maps back to \(\mathbb S^2\) and assemble them
along the common seam to obtain \(F_h^{(0)}\).
\State Compute the M\"obius map \(M\) satisfying
\(M(F_h^{(0)}(p_i))=q_i\), \(i=1,2,3\).
\State \Return \(F_h=M\circ F_h^{(0)}\).

\end{breakablealgorithm}

\subsection{Discrete soft-landmark reconstruction}
\label{subsec:discrete-soft-chartwise-problem}
\label{subsec:soft-landmark-welding-algorithm}

Use the piecewise-linear discretization and LSQC matrix \(A_{\nu^\pm}\)
introduced in Section~\ref{subsec: qc map with welding algorithm}.  Let
\(C^\pm\) evaluate a chart map at the landmark locations, by vertex selection
or barycentric interpolation, let \(b^\pm\) collect the planar target
coordinates, and let \(\Lambda^\pm\) be the diagonal matrix of positive
landmark weights.  On either chart the soft problem is
\begin{equation}
\label{problem:discrete-soft-lsqc}
 \min_U\;
 \frac12\|A_\nu U\|_2^2
 +
 \frac12\|\Lambda^{1/2}(CU-b)\|_2^2,
\end{equation}
subject to any hard normalization or seam values used in that stage.  Without
hard constraints, its normal equation is
\begin{equation}
\label{eq:soft-lsqc-normal-equation}
 (A_\nu^TA_\nu+C^T\Lambda C)U=C^T\Lambda b.
\end{equation}
If \(\ker A_\nu\cap\ker C=\{0\}\) and \(\|\nu\|_\infty<1\), the normal-equation matrix is positive definite, so \eqref{problem:discrete-soft-lsqc} has a unique minimizer.

The landmark rows remove the similarity null space when they observe two
suitable distinct vertices.  The full-rank results of
Xu and Lui~\cite{xu2026sbnopt}, summarized in
Section~\ref{subsec: qc map with welding algorithm}, give a uniform guarantee
for an edge pair and a generic guarantee for any fixed distinct pair.

The reconstruction uses \eqref{problem:discrete-soft-lsqc} twice.  The first
pair of chartwise solves includes the soft landmarks and, when available, the
previous boundary trace as a soft seam prior.  Numerical welding then aligns
the two boundary traces.  The second pair fixes the welded seam as Dirichlet
data while retaining the soft landmark terms.

\begin{breakablealgorithm}
{Soft-landmark two-chart welding reconstruction}
{alg:soft-welding-reconstruction}

\Require Two planar chart meshes \(\Omega_h^\pm\); facewise SBT coefficients
\(\nu_h^\pm\); soft landmark observations
\((C^\pm,b^\pm,\Lambda^\pm)\); optional soft boundary prior.
\Ensure A spherical reconstruction \(F_h\).

\State Solve \eqref{problem:discrete-soft-lsqc} independently on the two
charts, including the optional boundary prior among the weighted observations.
\State Extract the ordered boundary traces and compute \((\widetilde s^+,\widetilde s^-)=\operatorname{ZipperWeld}(s^+,s^-)\).
\State Solve \eqref{problem:discrete-soft-lsqc} again with
\(\widetilde s^\pm\) imposed as hard boundary values.
\State Project the two chart maps to \(\mathbb S^2\), assemble them along the
common seam, and apply the task-specific spherical alignment.
\State \Return \(F_h\).

\end{breakablealgorithm}

On each polygonal chart triangulation \(\Omega_h^\pm\) with facewise constant data, the quadratic objective in \eqref{problem:discrete-soft-lsqc} discretizes the corresponding chart contribution of \eqref{problem:continuous-chartwise-soft}, while the optional first-stage seam prior is an auxiliary splitting term. Whereas membership in \(\mathcal A_K^\circ\) couples the two charts simultaneously through seam compatibility and global quasiconformal homeomorphicity, Algorithm~\ref{alg:soft-welding-reconstruction} relaxes this coupled problem into two decoupled chartwise solves separated by the boundary welding step.

\section{Applications}
\label{sec:applications}

We now apply the SBT representation to two complementary problems: forward spectral compression of known spherical bijections, and inverse conditional registration of complete or partially masked cortical surfaces for multi-atlas anatomical transfer.

\subsection{Spectral compression of spherical maps}
\label{subsec:spectral-compression}

\subsubsection{Stability under spectral approximation}
\label{subsec:continuous-spectral-stability}

We relate SBT coefficient approximation to map perturbation in \(d_\infty\) following \eqref{eq:chart-admissible-class}. Let \(dA\) denote spherical area on \(\mathbb S^2\), with \(\|\mu\|_{L^r(\mathbb S^2)}:=(\int_{\mathbb S^2}|\mu|^r\,dA)^{1/r}\) (\(r\in[1,\infty)\)) and \(\|\mu\|_{L^\infty(\mathbb S^2)}:=\operatorname{ess\,sup}_{\mathbb S^2}|\mu|\); unit-modulus transition factors make \(|\mu-\widetilde\mu|\) coordinate-invariant.

\begin{theorem}[Stability of normalized reconstruction in \(L^r(\mathbb S^2)\)]
\label{thm:three-point-coefficient-stability}
Let \(\mu\) and \(\widetilde\mu\) be global Beltrami differentials induced by two weldable SBTs with \(\|\mu\|_{L^\infty(\mathbb S^2)},\|\widetilde\mu\|_{L^\infty(\mathbb S^2)}\le k<1\), and set \(K_b:=\frac{1+k}{1-k}\). Fix ordered triples of distinct points \(\boldsymbol p=(p_1,p_2,p_3)\) and \(\boldsymbol q=(q_1,q_2,q_3)\) on \(\mathbb S^2\), and let \(F_\mu,F_{\widetilde\mu}\) be the normalized solutions satisfying \(F_\mu(p_i)=F_{\widetilde\mu}(p_i)=q_i\) (\(i=1,2,3\)). Then \(d_\infty(F_\mu,F_{\widetilde\mu})\le C(k,r,\boldsymbol p,\boldsymbol q)\,\|\mu-\widetilde\mu\|_{L^r(\mathbb S^2)}\) for every \(r\in(2K_b,\infty]\).
\end{theorem}

\begin{proof}
See Supplementary Section~\ref{supp:proof-normalized-stability}, which combines Ahlfors--Bers bounds \cite{ahlfors1960riemann} with Astala's area-distortion bounds \cite{astala1994area}.
\end{proof}

When additional anchor correspondences are prescribed on a finite set \(\mathcal A\subset\mathbb S^2\), we measure spatial coverage by the spherical fill distance \(h_{\mathcal A}:=\sup_{x\in\mathbb S^2}\min_{a\in\mathcal A}d_{\mathbb S^2}(x,a)\).

\begin{theorem}[Multi-anchor error attenuation]
\label{thm:multi-anchor-qc-bound}
Let \(f,\widetilde f:\mathbb S^2\to\mathbb S^2\) be orientation-preserving
quasiconformal homeomorphisms whose Beltrami differentials \(\mu,\widetilde\mu\)
satisfy \(\|\mu\|_{L^\infty(\mathbb S^2)}\le k\) and
\(\|\widetilde\mu\|_{L^\infty(\mathbb S^2)}\le k\) (\(k<1\)), with
\(K_b:=(1+k)/(1-k)\). Suppose a finite set \(\mathcal A\subset\mathbb S^2\) contains
three points \(p_1,p_2,p_3\) with
\(\min_{1\le i<j\le 3}d_{\mathbb S^2}(p_i,p_j)\ge\delta_0\) and
\(\min_{1\le i<j\le 3}d_{\mathbb S^2}(f(p_i),f(p_j))\ge\delta_0\)
for some \(\delta_0>0\), and set
\(\varepsilon_{\mathcal A}:=\max_{a\in\mathcal A}
  d_{\mathbb S^2}(f(a),\widetilde f(a))\).
Then for every \(r\in(2K_b,\infty]\) (with \(2/\infty:=0\)),
\[
 d_\infty(f,\widetilde f)
 \le C(k,r,\delta_0)\bigl(
   h_{\mathcal A}^{1/K_b-2/r}
   \|\mu-\widetilde\mu\|_{L^r(\mathbb S^2)}
   +\varepsilon_{\mathcal A}
 \bigr).
\]
\end{theorem}

\begin{proof}
See Supplementary Section~\ref{supp:proof-normalized-stability}.
\end{proof}

Since \(N\) quasi-uniform anchors give \(h_{\mathcal A}=O(N^{-1/2})\), this attenuates Beltrami sensitivity by \(h_{\mathcal A}^{1/K_b-2/r}\) up to \(\varepsilon_{\mathcal A}\). Thus, denser and more accurate anchors reduce the error bound caused by approximating the Beltrami coefficient.

For the soft-landmark functional \eqref{problem:continuous-chartwise-soft} on
\(\mathcal A_K^\circ\), write
\(m_{\mathcal B}^{\mathrm{ch}}:=\inf_{f\in\mathcal A_K^\circ}\mathcal J_{\mathcal B}^{\mathrm{ch}}(f)\)
and \(\mathcal M_{\mathcal B}^{\mathrm{ch}}:=\{f\in\mathcal A_K^\circ:\mathcal J_{\mathcal B}^{\mathrm{ch}}(f)=m_{\mathcal B}^{\mathrm{ch}}\}\),
with \(\operatorname{dist}_\infty(f,\mathcal M):=\inf_{g\in\mathcal M}d_\infty(f,g)\)
for any nonempty \(\mathcal M\subset\mathcal A_K^\circ\).

\begin{theorem}[Stability of soft-landmark minimizers]
\label{thm:chartwise-soft-stability}
Under the setup of Theorem~\ref{thm:chartwise-soft-minimizer}\textup{(i)}, let
\(k\in(0,1)\) and \(r\in(K,\infty]\). With the remaining landmark weights fixed,
there exist \(\lambda_0>0\) and \(L>0\) such that whenever
\(\lambda_1,\lambda_2,\lambda_3\ge\lambda_0\), the following hold for all SBTs
\(\mathcal B\) and \(\widetilde{\mathcal B}\) on \((\Gamma,\phi^+,\phi^-)\) with
\(\|\mu_{\mathcal B}\|_{L^\infty(\mathbb S^2)},
  \|\mu_{\widetilde{\mathcal B}}\|_{L^\infty(\mathbb S^2)}\le k\):
\begin{enumerate}
\item[\textup{(i)}] 
Both \(\mathcal M_{\mathcal B}^{\mathrm{ch}}\) and
\(\mathcal M_{\widetilde{\mathcal B}}^{\mathrm{ch}}\) are nonempty,
\(|m_{\mathcal B}^{\mathrm{ch}}-m_{\widetilde{\mathcal B}}^{\mathrm{ch}}|\le L\,\|\mu_{\mathcal B}-\mu_{\widetilde{\mathcal B}}\|_{L^r(\mathbb S^2)}\),
and every global minimizer \(f_{\widetilde{\mathcal B}}\in\mathcal M_{\widetilde{\mathcal B}}^{\mathrm{ch}}\) satisfies \(\mathcal J_{\mathcal B}^{\mathrm{ch}}(f_{\widetilde{\mathcal B}})-m_{\mathcal B}^{\mathrm{ch}}\le 2L\,\|\mu_{\mathcal B}-\mu_{\widetilde{\mathcal B}}\|_{L^r(\mathbb S^2)}\).
\item[\textup{(ii)}] 
If SBTs \(\{\mathcal B_n\}\) on \((\Gamma,\phi^+,\phi^-)\) satisfy
\(\|\mu_{\mathcal B_n}\|_{L^\infty(\mathbb S^2)}\le k\) and
\(\|\mu_{\mathcal B_n}-\mu_{\mathcal B}\|_{L^r(\mathbb S^2)}\to 0\), then every
sequence of minimizers \(f_n\in\mathcal M_{\mathcal B_n}^{\mathrm{ch}}\)
satisfies \(\operatorname{dist}_\infty(f_n,\mathcal M_{\mathcal B}^{\mathrm{ch}})\to 0\).
\end{enumerate}
\end{theorem}

\begin{proof}
See Supplementary Section~\ref{supp:proof-chartwise-stability}.
\end{proof}

We now apply these bounds to spectral approximations of an SBT \(\mathcal B\) with a quasicircle cut \(\Gamma\). Let \(Q=[0,\pi]\times\mathbb S^1\) be parameterized by \((\theta,\phi)\in[0,\pi]\times[0,2\pi)\), equipped with the inner product \(\langle u,v\rangle_{L^2(Q)}:=\int_0^{2\pi}\!\int_0^\pi u(\theta,\phi)\,\overline{v(\theta,\phi)}\,d\theta\,d\phi\), and fix a common conformal coordinate convention away from the poles to represent both local coefficients as \(\mu:Q\to\mathbb D\) (the resulting coefficients depend on this convention). The radial bijection \(T(z)=\operatorname{atanh}(|z|)z/|z|\) and inverse \(T^{-1}(w)=\tanh(|w|)w/|w|\) (\(T(0)=T^{-1}(0)=0\)) commute with unit-modulus transitions; set \(\eta=T(\mu)\in L^2(Q)\). Using the \(L^2(Q)\)-orthonormal cosine--Fourier basis \(e_{k,\ell}(\theta,\phi)=c_k\cos(k\theta)e^{i\ell\phi}/\sqrt{2\pi}\) (\(k\ge 0\), \(\ell\in\mathbb Z\), \(c_0=1/\sqrt\pi\), \(c_k=\sqrt{2/\pi}\) for \(k\ge 1\)) with \(a_{k,\ell}:=\langle\eta,e_{k,\ell}\rangle_{L^2(Q)}\), for \(s\ge 0\) define
\[
 H^s_{\mathrm{cf}}(Q)
 :=\bigl\{\eta\in L^2(Q) :
 \|\eta\|_{H^s_{\mathrm{cf}}(Q)}^2
 :=\textstyle\sum_{k\ge 0,\ell\in\mathbb Z}(1+k^2+\ell^2)^s|a_{k,\ell}|^2<\infty
 \bigr\}.
\]
For \(M>0\), let \(\Lambda_M:=\{(k,\ell):k\ge 0,\ k^2+\ell^2\le M^2\}\); for finite \(\Lambda\) and \(c\in(0,1)\), set \(\eta_\Lambda:=\sum_{(k,\ell)\in\Lambda}a_{k,\ell}e_{k,\ell}\) and \(\widehat\mu_{\Lambda,c}:=P_c(T^{-1}(\eta_\Lambda))\), where \(P_c(z):=\min(1,c/|z|)z\) for \(z\ne 0\) and \(P_c(0):=0\) (so \(\widehat\mu_{\Lambda,c}=T^{-1}(\eta_\Lambda)\) a.e.\ if \(\|\eta_\Lambda\|_{L^\infty(Q)}\le\operatorname{atanh}c\)).

\begin{theorem}[Spectral SBT approximation in \(L^r(\mathbb S^2)\) and \(L^\infty(\mathbb S^2)\)]
\label{thm:uniform-spectral-beltrami-approximation}
Suppose \(\|\mu\|_{L^\infty(\mathbb S^2)}\le\rho<1\) and fix \(c\in[\rho,1)\cap(0,1)\). For every finite \(\Lambda\), \(\|\widehat\mu_{\Lambda,c}\|_{L^\infty(\mathbb S^2)}\le c<1\), so \(\widehat\mu_{\Lambda,c}\) defines a weldable SBT with the original quasicircle cut and disk charts. For every finite \(r\in[2,\infty)\) with conjugate exponent \(r'=r/(r-1)\):
\begin{enumerate}
\item[(i)] \emph{(General \(L^2\) latent fields.)} \(\|\mu-\widehat\mu_{\Lambda,c}\|_{L^r(\mathbb S^2)} \le (2c)^{1-2/r}\bigl(\sum_{(k,\ell)\notin\Lambda}|a_{k,\ell}|^2\bigr)^{1/r}\), which tends to zero as \(M\to\infty\) whenever \(\Lambda\supset\Lambda_M\).
\item[(ii)] \emph{(Sobolev decay on low-frequency balls.)} If \(\eta\in H^s_{\mathrm{cf}}(Q)\) for some \(s>1-2/r\) and \(\Lambda\supset\Lambda_M\), then \(\|\mu-\widehat\mu_{\Lambda,c}\|_{L^r(\mathbb S^2)} \le C_{r,s}(1+M^2)^{-\frac12(s-1+2/r)}\|\eta\|_{H^s_{\mathrm{cf}}(Q)}\); when \(s>1\), \(\|\mu-\widehat\mu_{\Lambda,c}\|_{L^\infty(\mathbb S^2)}\le C_s(1+M^2)^{(1-s)/2}\|\eta\|_{H^s_{\mathrm{cf}}(Q)}\) also holds.
\item[(iii)] \emph{(Hybrid low-frequency plus dominant high-frequency support.)} If \(\Lambda=\Lambda_M\cup S_{N_1}\), where \(S_{N_1}\subset\Lambda_M^c\) selects \(N_1\) modes of largest modulus \(|a_{k,\ell}|\), and \(\{a_{k,\ell}\}_{(k,\ell)\notin\Lambda_M}\in\ell^p\) for some \(p\in(0,r')\), then \(\|\mu-\widehat\mu_{\Lambda,c}\|_{L^r(\mathbb S^2)} \le \pi^{-(1-2/r)}(N_1+1)^{-(1/p-1+1/r)}\bigl(\sum_{(k,\ell)\notin\Lambda_M}|a_{k,\ell}|^p\bigr)^{1/p}\).
\end{enumerate}
\end{theorem}

\begin{proof}
See Supplementary Section~\ref{supp:proof-spectral-approximation}.
\end{proof}

Combining Theorem~\ref{thm:uniform-spectral-beltrami-approximation} with our
stability bounds links spectral truncation to map error under the common
dilatation \(K_b=(1+c)/(1-c)\) (since \(\|\mu\|_{L^\infty(\mathbb S^2)},
\|\widehat\mu_{\Lambda,c}\|_{L^\infty(\mathbb S^2)}\le c\) for every finite \(\Lambda\)):
\begin{itemize}
\item \emph{Normalized and multi-anchor reconstruction.}
For finite \(r>2K_b\), Theorem~\ref{thm:three-point-coefficient-stability}
gives \(d_\infty(F_\mu,F_{\widehat\mu_{\Lambda,c}})\le C\|\mu-\widehat\mu_{\Lambda,c}\|_{L^r(\mathbb S^2)}\to 0\)
(\(\Lambda\supset\Lambda_M\), \(M\to\infty\)); under anchors on \(\mathcal A\),
Theorem~\ref{thm:multi-anchor-qc-bound} multiplies this spectral error term by
\(h_{\mathcal A}^{1/K_b-2/r}\) (up to \(C\varepsilon_{\mathcal A}\), vanishing
for exact anchors). For \(\eta\in H^s_{\mathrm{cf}}(Q)\) (\(s>1-1/K_b\)) or
high-frequency \(\ell^p\) tails (\(p\in(0,2)\)), parts~\textup{(i)}--\textup{(iii)}
yield algebraic rates in \(M\) or \(N_1\) (Remark~\ref{rem:spectral-map-rates}
in Supplementary Section~\ref{supp:proof-spectral-approximation}).
\item \emph{Soft-landmark reconstruction.}
Under the setup of Theorem~\ref{thm:chartwise-soft-minimizer}\textup{(i)} and
Theorem~\ref{thm:chartwise-soft-stability} with \(k=c\),
\(\lambda_1,\lambda_2,\lambda_3\ge\lambda_0\), and finite \(r>\max(2,K)\),
letting \(\mathcal B_{\Lambda,c}\) be the SBT of \(\widehat\mu_{\Lambda,c}\),
Theorem~\ref{thm:chartwise-soft-stability} gives
\(|m_{\mathcal B}^{\mathrm{ch}}-m_{\mathcal B_{\Lambda,c}}^{\mathrm{ch}}|\le L\,\|\mu-\widehat\mu_{\Lambda,c}\|_{L^r(\mathbb S^2)}\)
for every finite \(\Lambda\), and minimizers
\(f_{\mathcal B_{\Lambda,c}}\in\mathcal M_{\mathcal B_{\Lambda,c}}^{\mathrm{ch}}\)
satisfy \(\operatorname{dist}_\infty(f_{\mathcal B_{\Lambda,c}},
\mathcal M_{\mathcal B}^{\mathrm{ch}})\to 0\) as \(\Lambda\supset\Lambda_M\),
\(M\to\infty\).
\end{itemize}

We next discretize this scheme by sampling the facewise latent field on a latitude--longitude grid, followed by a polar DCT and an azimuthal FFT.

\subsubsection{Discrete DCT--DFT compression and map reconstruction}
\label{subsec:chart-transition-latent-dct-dft-implementation}
Given a source spherical triangulation \((V_0,F)\), a spherical bijection \(f:V_0\to\mathbb S^2\), and a storage budget \(B\), our goal is to encode \(f\) within budget \(B\) so as to minimize the reconstruction error of the bijection \(\widehat f\) recovered from \((V_0,F)\) and the stored representation alone. We first compute a rotation \(R_{\mathrm{align}}\in SO(3)\) aligning \(V_0\) to \(f(V_0)\) and set \(V=R_{\mathrm{align}}V_0\). After storing \(R_{\mathrm{align}}\), the task reduces to compressing the spherical bijection from \((V,F)\) to \((f(V_0),F)\).

Next, we choose the equatorial loop \(\Gamma_h\) of \(n_{\mathrm{seam}}\) vertices on \((V,F)\), splitting the mesh faces into two hemispherical subsets \(F=\mathcal F_1\sqcup\mathcal F_2\). Following Section~\ref{subsec: qc map with welding algorithm}, we parameterize \(\mathcal F_1\) and \(\mathcal F_2\) by the stereographic coordinates \(z_S=\pi_S(x,y,z)\) and \(z_N=\pi_N(x,y,z)\) (with the transition relation \(z_S=1/z_N\)), respectively, and compute on each face \(T\in F\) the local SBT coefficient \(\mu_T\in\mathbb D\) of the map from \((V,F)\) to \((f(V_0),F)\) in its assigned coordinate chart. Because a Beltrami differential transforms as a spin-\(2\) quantity rather than an ordinary scalar field across charts, the transition map \(z_S=1/z_N\) induces the phase relation
\[
\mu_T^{g}=\mu_T,\quad T\in\mathcal F_1,
\qquad
\mu_T^{g}=e^{-4i\phi_T}\mu_T,\quad T\in\mathcal F_2,
\]
where \(\phi_T=\operatorname{mod}(\operatorname{atan2}(c_T^y,c_T^x),2\pi)\in[0,2\pi)\) denotes the azimuth of the face centroid \(c_T=(c_T^x,c_T^y,c_T^z)\) on \(V\). Multiplying the values on \(\mathcal F_2\) by \(e^{-4i\phi_T}\) places both charts under a single coordinate convention. To ensure that spectral truncation always yields admissible coefficients inside the unit disk, we map \(\mu_T^g\in\mathbb D\) bijectively onto \(\mathbb C\) via the radial map \(\eta_T=T(\mu_T^g)=(\operatorname{atanh}|\mu_T^g|/|\mu_T^g|)\mu_T^g\) (with \(\eta_T=0\) at \(\mu_T^g=0\)); during decoding, \(T^{-1}\) maps any recovered latent value back into \(\mathbb D\), and multiplying \(\mathcal F_2\) by \(e^{4i\phi_T}\) restores the chartwise coefficients.

\paragraph{Fixed-budget allocation and spectral coding}
Distortion-based representation alone specifies local quasiconformal geometry, while spatial anchors reduce global error (Theorem~\ref{thm:multi-anchor-qc-bound}). Because global accuracy depends jointly on denser anchors (smaller fill distance \(h_{\mathcal A}\)) and finer spectral approximation of \(\mu\) (Theorem~\ref{thm:uniform-spectral-beltrami-approximation}), allocating too few bytes to either component degrades reconstruction. We divide the available storage among the seam, interior anchors, and spectral coefficients, which respectively guide boundary matching, global positioning, and local distortion. Deducting a fixed \(h=32\)-byte header (storing \(R_{\mathrm{align}}\), counts, and two quantization scales; Supplementary Section~\ref{supp:rd-encoding-allocation}), we therefore adopt fixed shares across all budgets: \(\alpha_{\mathrm{seam}}=0.08\) for \(\Gamma_h\), \(\alpha_{\mathrm{anc}}=0.45\) of the post-seam budget for interior anchors (\(55\%\) for spectral modes), and \(\beta_{\mathrm{low}}=0.85\) of the spectral budget for low-frequency modes, determining \((S,A,L,J)\) below:
\begin{itemize}[leftmargin=1.8em,itemsep=2pt,topsep=3pt]
\item \emph{Seam subsampling and interior FPS anchors (\(S,A\)).} Along the \(n_{\mathrm{seam}}\)-vertex loop \(\Gamma_h\), we retain \(S=\min\bigl(n_{\mathrm{seam}},\max(16,\operatorname{round}(\alpha_{\mathrm{seam}}B/4))\bigr)\) equispaced points' targets. When decoding, the other points' destinations are obtained by spherical linear interpolation (SLERP) to form the \(n_{\mathrm{seam}}\)-vertex seam prior \(p^{(0)}\). From the post-seam budget \(C:=B-h-4S\) with \(A=\max\bigl(8,\operatorname{round}(\alpha_{\mathrm{anc}}C/4)\bigr)\), farthest-point sampling (FPS) on \(V\setminus\Gamma_h\) from fixed seed \(a_1\), \[a_{k+1}=\arg\max_{v\in V\setminus\Gamma_h}\min_{1\le j\le k}d_{\mathbb S^2}(v,a_j),\] selects \(A\) ordered interior anchors \((a_1,\dots,a_A)\) with fixed tie-breaking so their indices need no storage, and the fill distance \(h_{\mathcal A}\) of these nested prefixes is nonincreasing in \(A\) (cf.\ Theorem~\ref{thm:multi-anchor-qc-bound}). Each seam or anchor target \(q_a=f(a)\in\mathbb S^2\) is quantized in \((\theta,\phi)\in[0,\pi]\times[0,2\pi)\) as two \(16\)-bit (\(2\)-byte) unsigned integers (\(4\) bytes/point).
\item \emph{Hybrid DCT--DFT coding on a fixed \(128\times 256\) grid (\(L,J\)).} Using centroid angles \((\theta_T,\phi_T)\) on \(V\), we sample \(\eta_T\) onto a \(128\times 256\) regular \((\theta,\phi)\) grid \(\boldsymbol g=\boldsymbol g^{(1)}+i\boldsymbol g^{(2)}\) on \(Q=[0,\pi]\times\mathbb S^1\) by bilinear interpolation (\(\boldsymbol g^{(1)}=\operatorname{Re}\boldsymbol g\), \(\boldsymbol g^{(2)}=\operatorname{Im}\boldsymbol g\)), and apply a 1D DCT along \(\theta\) and a 1D DFT along \(\phi\) separately to each real channel \(\boldsymbol g^{(c)}\) (\(c\in\{1,2\}\)), producing \(\widehat{\boldsymbol g}^{(c)}\in\mathbb C^{128\times 256}\) with entries \(\widehat g^{(c)}(k,\ell)\) (\(0\le k\le 127\), \(0\le\ell\le 255\)). Real-input DFT symmetry gives
\[
 \widehat g^{(c)}(k,\,256-\ell)=\overline{\widehat g^{(c)}(k,\ell)},
 \qquad 1\le\ell\le 127,
\]
leaving \(128\times 129\) independent entries per channel (\(0\le k\le 127\), \(0\le\ell\le 128\)) and \(N_{\mathrm{slot}}=2\times 128\times 129=33{,}024\) half-spectrum entries \(\boldsymbol z=(z_1,\dots,z_{N_{\mathrm{slot}}})\in\mathbb C^{N_{\mathrm{slot}}}\). Across the full spectra,
\[
 \sum_{c=1}^{2}\sum_{k=0}^{127}\sum_{\ell=0}^{255}\bigl|\widehat g^{(c)}(k,\ell)\bigr|^2
 =\sum_{i=1}^{N_{\mathrm{slot}}} m_i\,|z_i|^2,
 \qquad
 m_i:=
 \begin{cases}
  1, & \ell\in\{0,128\},\\
  2, & 1\le\ell\le 127,
 \end{cases}
\]
with weight \(m_i=2\) for conjugate pairs \((\ell,256-\ell)\) and \(m_i=1\) for self-conjugate columns.

We encode retained entries via standard uniform symmetric \(8\)-bit scalar quantization~\cite{gersho2012vector} separately on low- and high-frequency groups \(\mathcal I_{\mathrm{low}}\) and \(\mathcal I_{\mathrm{high}}\) using group scale
\[
 s_G := \frac{1}{127}\max_{i\in G}\max\bigl(|\operatorname{Re}z_i|,\,|\operatorname{Im}z_i|\bigr),
 \qquad G\in\{\mathcal I_{\mathrm{low}},\mathcal I_{\mathrm{high}}\},
\]
rounding each component \(u\) to \(q=\operatorname{round}(u/s_G)\in\{-127,\dots,127\}\) (\(1\)-byte signed integer, \(\widehat u=s_G q\)), so each complex value takes \(1+1=2\) bytes. From \(R:=C-4A\), fraction \(\beta_{\mathrm{low}}=0.85\) stores the first \(L=\min\bigl(N_{\mathrm{slot}},\lfloor\beta_{\mathrm{low}}R/2\rfloor\bigr)\) entries \(\mathcal I_{\mathrm{low}}\) sorted a priori by \((k/127)^2+(\ell/128)^2\) at \(2\) bytes each. The remaining bytes store \(J=\min\bigl(N_{\mathrm{slot}}-L,\lfloor(R-2L)/4\rfloor\bigr)\) additional entries \(\mathcal I_{\mathrm{high}}\subset\{1,\dots,N_{\mathrm{slot}}\}\setminus\mathcal I_{\mathrm{low}}\) of largest energy \(m_i|z_i|^2\) (analogous to Theorem~\ref{thm:uniform-spectral-beltrami-approximation}\textup{(iii)}) along with each position index \(i\in\{1,\dots,33{,}024\}\); since \(33{,}024<2^{16}\), each index fits in one \(16\)-bit (\(2\)-byte) unsigned integer (\(2+2=4\) bytes/entry). When \(R\ge 2N_{\mathrm{slot}}\), we set \(L=N_{\mathrm{slot}}\), \(J=0\), and assign \(C-2N_{\mathrm{slot}}\) to extra FPS anchors \(A\). Together with the \(32\)-byte header, storage satisfies \(32+4(S+A)+2(L+J)+2J\le B\).
\end{itemize}

\paragraph{Map reconstruction}
The first solve estimates the two boundary traces for welding; the second uses the common welded boundary to assemble the two chart maps.
From \((V_0,F)\) and the stored data, we recover \(V=R_{\mathrm{align}}V_0\), insert the \(L+J\) dequantized modes into \(\widehat{\boldsymbol z}\), restore columns \(129\le\ell\le 255\) by conjugate symmetry, invert DCT--DFT and bilinear sampling, apply \(T^{-1}\) into \(\mathbb D\), and multiply \(\mathcal F_2\) by \(e^{4i\phi_T}\) to obtain \(\widehat\mu_T\); concurrently, SLERP reconstructs \(p^{(0)}\) and decodes \(\{q_a\}_{a\in\mathcal A}\). Because quantized anchors carry discretization residuals, hard constraints can amplify shear. Using stereographic domains \(\Omega_1,\Omega_2\) of \(\mathcal F_1,\mathcal F_2\) (oriented away from poles; Supplementary Section~\ref{supp:rd-encoding-allocation}), chartwise restrictions \(\widehat\mu_j\), anchors \(\mathcal A_j\), and stereographic coordinates \(q_{a,j},p_j^{(0)}\), two-stage reconstruction (Section~\ref{subsec:soft-landmark-welding-algorithm}, Algorithm~\ref{alg:soft-welding-reconstruction}) first solves \eqref{problem:discrete-soft-lsqc} on both charts:
\[
 f_j^{(0)}
 =\arg\min_{f_h}\left[
  E_{\mathrm{LSQC},h}(U_{f_h};\widehat\mu_j,\Omega_j)
  +\frac{\lambda_{\mathrm{seam}}}{2}\bigl\|f_h|_{\partial\Omega_j}-p_j^{(0)}\bigr\|_2^2
  +\frac{1}{2}\sum_{a\in\mathcal A_j}w_a\,\bigl|f_h(a)-q_{a,j}\bigr|^2
 \right],
\]
with \(\lambda_{\mathrm{seam}}=0.1\) and uniform anchor weight \(w_a=36\). We then weld the two boundary traces and align the welded curve to \(p^{(0)}\) by a M\"obius transformation (Supplementary Section~\ref{supp:rd-decoding-repair}) to obtain the common boundary trace \(p^{(1)}\). Stage two imposes \(p^{(1)}\) as a hard Dirichlet boundary condition:
\[
 f_j^{(1)}
 =\arg\min_{f_h:\,f_h|_{\partial\Omega_j}=p_j^{(1)}}\left[
  E_{\mathrm{LSQC},h}(U_{f_h};\widehat\mu_j,\Omega_j)
  +\frac{1}{2}\sum_{a\in\mathcal A_j}w_a\,\bigl|f_h(a)-q_{a,j}\bigr|^2
 \right].
\]
Projecting \(f_1^{(1)},f_2^{(1)}\) onto \(\mathbb S^2\) yields \(\widehat f(V_0)\), with a lightweight local orientation safeguard applied when needed (Supplementary Section~\ref{supp:rd-decoding-repair}). A summary is given in Algorithm~\ref{alg:qc-compression-reconstruction}.
\capstartfalse
\begin{figure}[t]
{\small\linespread{0.92}\selectfont
\refstepcounter{breakablealgorithm}\label{alg:qc-compression-reconstruction}%
\noindent\rule{\linewidth}{0.4pt}\par
\noindent\textbf{Algorithm~\thebreakablealgorithm}\quad Beltrami compression and map reconstruction\par
\noindent\rule{\linewidth}{0.4pt}\par
\begin{algorithmic}[1]
\Require Source mesh \((V_0,F)\), spherical bijection \(f:V_0\to\mathbb S^2\), byte budget \(B\), equatorial loop \(\Gamma_h\), and FPS seed \(a_1\).
\Ensure Compressed bitstream within budget \(B\) and reconstructed map \(\widehat f(V_0)\).
\State Compute rotation \(R_{\mathrm{align}}\in SO(3)\) aligning \(V_0\) to \(f(V_0)\), store \(R_{\mathrm{align}}\), and set \(V=R_{\mathrm{align}}V_0\).
\State Partition \(F=\mathcal F_1\sqcup\mathcal F_2\) along \(\Gamma_h\), compute chartwise \(\mu_T\), phase-aligned \(\mu_T^g\), and latent field \(\eta_T=T(\mu_T^g)\).
\State Determine \((S,A,L,J)\) using \((\alpha_{\mathrm{seam}},\alpha_{\mathrm{anc}},\beta_{\mathrm{low}})=(0.08,0.45,0.85)\); store \(S\) seam targets, \(A\) FPS anchors, and two-scale spectral modes on \(\mathcal I_{\mathrm{low}}\cup\mathcal I_{\mathrm{high}}\).
\State \emph{Decode:} set \(V=R_{\mathrm{align}}V_0\), recover \(\widehat\mu_T\) via inverse DCT--DFT and \(T^{-1}\), reconstruct \(p^{(0)}\) by SLERP and \(\{q_a\}_{a\in\mathcal A}\) from quantized angles.
\State Solve stage one of Algorithm~\ref{alg:soft-welding-reconstruction} and apply a M\"obius transformation to obtain \(p^{(1)}\), fix \(p^{(1)}\) in stage two, and project onto \(\mathbb S^2\) to obtain \(\widehat f(V_0)\).
\end{algorithmic}
\noindent\rule{\linewidth}{0.4pt}
}
\end{figure}
\capstarttrue

\subsection{SBT estimation for cortical registration and multi-atlas transfer with partial information given}
\label{subsec:cortical-method}

While Section~\ref{subsec:spectral-compression} encodes a known spherical bijection into spectral SBT data, cortical registration poses the inverse problem: given cortical geometric features (sulcal depth and curvature) on a subject hemisphere, we seek an orientation-preserving bijection from a common template sphere to the subject sphere to transfer anatomical parcellations and primary sulcal landmarks. Furthermore, it is possible that data over an arbitrary lesion is missing after surgery or observations on some regions are uncertain due to artifact \cite{andersen2010cost,radwan2021virtual}. When only partial information is available, obtaining a reliable registration result is challenging.
\begin{figure}[!t]
    \centering
    \includegraphics[width=\textwidth]{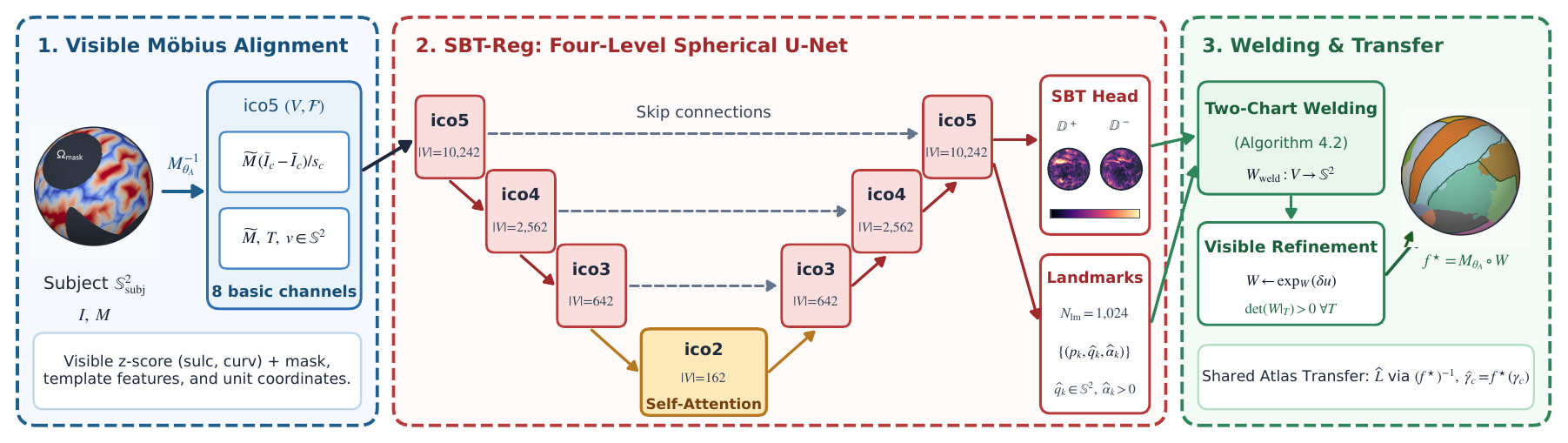}
    \caption{SBT-Reg cortical registration and anatomical transfer (Algorithm~\ref{alg:conditional-sbt-cortical}): (1) visible \(6\)-parameter M\"obius alignment onto \(\mathrm{ico5}\) forming \(8\) basic input channels; (2) four-level spherical U-Net across \(\mathrm{ico5}\) to \(\mathrm{ico2}\) with \(\mathrm{ico2}\) self-attention directly predicting two-chart SBT fields \(|\widehat\mu_T|<r_{\max}\) on \(\mathbb D^\pm\) and uncertainty-weighted soft landmarks \(\{(p_k,\widehat q_k,\widehat\alpha_k)\}\); and (3) two-chart soft-landmark welding and refinement yielding the fold-free bijection \(f^\star=M_{\theta_A}\circ W\).}
    \label{fig:cortical-architecture}
\end{figure}
To register a subject with complete or partially observed cortical features, we introduce \textbf{SBT-Reg} (Figure~\ref{fig:cortical-architecture}). We first fit a global M\"obius alignment using the observed features. A spherical U-Net then predicts the SBT and confidence-weighted landmarks for the residual deformation, which we reconstruct by two-chart welding.
We use a fixed subdivided icosahedral template mesh $(V,\mathcal F)$.
As in Section~\ref{subsec:two-chart-validation}, the template is ico5, with $|V|=10{,}242$ vertices
and $|\mathcal F|=20{,}480$ faces. The cut partitions the faces into
two chart sets, $\mathcal F=\mathcal F_1\cup\mathcal F_2$. Once a bijection \(f^\star:(V,\mathcal F)\to\mathbb S^2_{\mathrm{subj}}\) is obtained, its inverse \((f^\star)^{-1}\) maps all native vertices \(v\in V_{\mathrm{nat}}\) of the subject mesh \((V_{\mathrm{nat}},\mathcal F_{\mathrm{nat}})\) back to the common template space.
\subsubsection{M\"obius normalization by observed features}
\label{subsubsec:visible-mobius}

Individual spheres differ from the template by global rotation and conformal scale. Because M\"obius post-composition preserves the source SBT, we can estimate this global alignment separately and use the network in the next subsection to estimate the remaining local deformation. 

Let $I_{\mathrm{sc}}:\mathbb S^2_{\mathrm{subj}}\to\mathbb R^2$ and $T_{\mathrm{sc}}:\mathbb S^2\to\mathbb R^2$ denote the subject and template sulcal-depth and mean-curvature fields, and let $M:\mathbb S^2_{\mathrm{subj}}\to\{0,1\}$ be the subject's visibility mask partitioning $\Omega_{\mathrm{vis}}=\{M=1\}$ and $\Omega_{\mathrm{mask}}=\{M=0\}$ ($\Omega_{\mathrm{mask}}=\emptyset$ when complete). At smoothing scale $\sigma$, we use
\[
    I_{\mathrm{sc}}^{(\sigma)}(x)
    = \frac{G_\sigma(M I_{\mathrm{sc}})(x)}{G_\sigma(M)(x)}
    \quad \text{for observed } x,
    \qquad
    T_{\mathrm{sc}}^{(\sigma)} = G_\sigma(T_{\mathrm{sc}}),
\]
where $G_\sigma$ is spherical heat smoothing. Dividing by the
smoothed mask prevents missing measurements from pulling nearby
feature values toward zero. 
We compare the two channels using weighted Pearson correlation.
The weight $w_\theta(v)=m_v M(M_\theta(v))$ is the template vertex
area $m_v$ if the mapped subject location is observed, and zero
otherwise. The matching loss is
\[
    L_{\mathrm{corr}}(F^\sigma,G^\sigma;w_\theta)
    = 1-\frac{1}{2}\sum_{c=1}^{2}
      \operatorname{Corr}_{w_\theta}(F_c,G_c),
\]
where $F_c(v)$ is channel $c$ of the smoothed subject features \(I_{\mathrm{sc}}^{(\sigma)}\) evaluated at $M_\theta(v)$, and $G_c(v)$ is the same channel of the template features \(T_{\mathrm{sc}}^{(\sigma)}\) evaluated at $v$. Because spherical rotational alignment is nonconvex and the highly curved sulci create spurious local minima under large initial offsets, we estimate \(\theta\) across two spherical heat-smoothing scales \(\sigma_{\mathrm{coarse}}>\sigma_{\mathrm{med}}\): starting from rotations sampled uniformly on \(\mathrm{SO}(3)\), we first select the best-matching candidate orientations at the strongly smoothed scale \(\sigma_{\mathrm{coarse}}\) to align large-scale primary sulcal structure, and then refine all six M\"obius parameters using both the coarse and medium scales:
\begin{equation}
\label{eq:visible-mobius-fit}
    \theta_A
    = \arg\min_{\theta\in\mathbb R^6}
    \left[
        \sum_{\sigma\in\{\sigma_{\mathrm{coarse}},\sigma_{\mathrm{med}}\}}
        L_{\mathrm{corr}}(F^\sigma,G^\sigma;w_\theta)
        + \lambda_{\mathrm{mob}}\|\alpha\|_2^2
    \right],
\end{equation}
where a \(6\)-parameter global M\"obius map \(M_\theta:\mathbb S^2\to\mathbb S^2_{\mathrm{subj}}\), parameterized by \(\theta=(\omega,\alpha)\in\mathbb R^3\times\mathbb R^3\) via \(Q(\omega)=\exp([\omega]_\times)\in\mathrm{SO}(3)\), \(a(\alpha)=(\tanh\|\alpha\|_2/\|\alpha\|_2)\alpha\in\mathbb B^3\) (\(a(0)=0\)), and \(M_\theta(v)=Q(\omega)\bigl((1-\|a\|_2^2)v+2(1+a\cdot v)a\bigr)/(1+2a\cdot v+\|a\|_2^2)\).

\subsubsection{Residual registration from SBT and soft landmarks}
\label{subsubsec:conditional-sbt-prior}

The M\"obius map \(M_{\theta_A}\) aligns the subject and template cortical features at a global scale but fine-scale misalignments still remain. We therefore train a network predicting the SBT and landmark information to estimate a residual quasiconformal self-map \(W\) of the template sphere and then the final template-to-subject registration is
\(    f^\star = M_{\theta_A}\circ W.
\)
Since \(M_{\theta_A}\) is conformal, \(W\) and \(f^\star\) have the same source SBT class. In particular, it runs two steps in order: (i) predicting bounded \(\widehat\mu\) and weighted landmarks on \((V,\mathcal F)\); and (ii) welding \(W_{\mathrm{weld}}\) via Algorithm~\ref{alg:soft-welding-reconstruction} and refining \(W_{\mathrm{weld}}\) on the visible region to obtain the final \(W\).

\paragraph{Network input and outputs.}
We use the global map $M_{\theta_A}$ to sample the subject features and visibility mask on the template mesh. Define
\(\widetilde M(v)=\mathbb I[M(M_{\theta_A}(v))>1/2]\in\{0,1\}\)
and partition $V$ into $\widetilde\Omega_{\mathrm{vis}}
=\{v\in V:\widetilde M(v)=1\}$ and
$\widetilde\Omega_{\mathrm{mask}}
=\{v\in V:\widetilde M(v)=0\}$.
We standardize each channel of $I_{\mathrm{sc}}\circ M_{\theta_A}$ by subtracting its mean and dividing by its standard deviation, both computed over the visible vertices $\widetilde\Omega_{\mathrm{vis}}$. We then set the values at masked vertices $\widetilde\Omega_{\mathrm{mask}}$ to zero. Let
$\widetilde I\in\mathbb R^{|V|\times 2}$ denote the resulting feature
field. Each template vertex carries eight input channels:
$\widetilde I(v)$, $\widetilde M(v)$, $T_{\mathrm{sc}}(v)$, and the
three coordinates of $v\in\mathbb S^2$.
A four-level spherical U-Net applies tangent-plane residual blocks and self-attention to process these inputs and give features \(x\in\mathbb R^{|V|\times 64}\) for two prediction heads (architecture in Section~\ref{supp:cortical-implementation}):
\begin{enumerate}[topsep=2pt,itemsep=1pt]
\item \emph{Hyperbolic SBT head.} On each face \(T\in\mathcal F\) in frame \((e_{T,1},e_{T,2})\), an MLP maps face-mean and tangential derivatives of \(x\) to \(\widehat\xi_T\in\mathbb C\); phase \(\gamma_T\in\mathbb S^1\) gives the latent coefficient \(\widehat\eta_T=\gamma_T\overline{\widehat\xi_T}\) in the $z_S$ stereographic convention of Section~\ref{subsec:chart-transition-latent-dct-dft-implementation} (Section~\ref{supp:cortical-implementation}). On \(\mathcal F_2\), the transition \(z_S=1/z_N\) contributes the factor \(e^{-4i\phi_T}\) to \(\gamma_T\), since \(\overline{dz_N/dz_S}/(dz_N/dz_S)=e^{-4i\phi_T}\) at the face azimuth \(\phi_T\). We bound the predicted coefficient by setting
\begin{equation}
\label{eq:bounded-hyperbolic-mu}
 \widehat\mu_T^g = r_{\max}\frac{\tanh(|\widehat\eta_T|/r_{\max})}{|\widehat\eta_T|}\widehat\eta_T\in\mathbb D_{r_{\max}}
\end{equation}
with \(r_{\max}=0.90\). The coefficient \(\widehat\mu_T^g\) is already in native coordinates on \(\mathcal F_1\). On \(\mathcal F_2\), we multiply it by \(e^{4i\phi_T}\) to restore the native chart coordinates. 
\item \emph{Confidence-weighted soft-landmark head.} On \(N_{\mathrm{lm}}=1{,}024\) farthest-point anchors \(\{p_k\}\subset V\), an MLP predicts \(\widehat q_k=\exp_{p_k}(\widehat u_k)\in\mathbb S^2\) and confidences \(\widehat\alpha_k>0\) (Section~\ref{supp:cortical-implementation}). With \(75\)th percentile \(\alpha_{0.75}\), \(w_k=\lambda_0(\widehat\alpha_k/\alpha_{0.75})^\gamma\) (\(\lambda_0=6,\gamma=2\)) anchors \(\widetilde\Omega_{\mathrm{vis}}\) and decays in \(\widetilde\Omega_{\mathrm{mask}}\), letting \(\widehat\mu\) govern missing regions.
\end{enumerate}

\paragraph{Joint training objective.}
For each training hemisphere, the reference registration \(R_{\mathrm{ref}}:\mathbb S^2\to\mathbb S^2_{\mathrm{subj}}\) is precomputed from the complete, unmasked cortical surface using FreeSurfer spherical registration \cite{fischl2012freesurfer}, before applying online complete, spherical-cap, or irregular masks to the input features (optimization details in Section~\ref{supp:cortical-implementation}). Removing the global alignment gives \(W_{\mathrm{ref}} = M_{\theta_A}^{-1}\circ R_{\mathrm{ref}}\), which provides target correspondences \(W_{\mathrm{ref}}(p_k)\) for all \(1{,}024\) anchors (including those inside \(\widetilde\Omega_{\mathrm{mask}}\)) and reference distortion fields for the SBT head.
Let \(\mu_{\mathrm{ref},T}\) be the facewise Beltrami coefficient of \(W_{\mathrm{ref}}\) in the native chart and let \(\mu_{\mathrm{ref},T}^{g}\) denote the same coefficient in the $z_S$ stereographic convention of Section~\ref{subsec:chart-transition-latent-dct-dft-implementation}. For \(|\mu_{\mathrm{ref},T}^{g}|<r_{\max}\), the reference latent target \(\eta_{\mathrm{ref},T}\) is obtained by inverting \eqref{eq:bounded-hyperbolic-mu} on \(\mu_{\mathrm{ref},T}^{g}\), with \(\eta_{\mathrm{ref},T}=0\) when \(\mu_{\mathrm{ref},T}^{g}=0\). Write \(\Delta\eta_T=\widehat\eta_T-\eta_{\mathrm{ref},T}\) for the complex latent error on face \(T\).
Let \(\mathcal E_{\mathcal F}\) be the set of unordered pairs of faces that share a mesh edge. We write \(T\sim T'\) when \(\{T,T'\}\in\mathcal E_{\mathcal F}\), and the two heads are trained with the loss:
\begin{equation}
\label{eq:conditional-sbt-loss}
 \mathcal L
 =
 \lambda_{\mathrm{lm}}\mathcal L_{\mathrm{lm}}
 +\lambda_{\mathrm{lat}}\mathcal L_{\mathrm{lat}}
 +\lambda_\mu\mathcal L_\mu
 +\lambda_{\mathrm{pde}}\mathcal L_{\mathrm{pde}}
 +\lambda_{\mathrm{sm}}\mathcal L_{\mathrm{sm}},
\end{equation}
where
\[
\begin{aligned}
 \mathcal L_{\mathrm{lm}}
 &= \frac{1}{N_{\mathrm{lm}}}\sum_{k=1}^{N_{\mathrm{lm}}}\Bigl[e_k + \beta_{\mathrm{unc}}\bigl(\widehat\alpha_k e_k^2 - \log\widehat\alpha_k\bigr)\Bigr],
 &\quad e_k &= d_{\mathbb S^2}\bigl(\widehat q_k, W_{\mathrm{ref}}(p_k)\bigr), \\[-2pt]
 \mathcal L_{\mathrm{lat}}
 &= \sum_{T\in\mathcal F}|T|\,\bigl[\ell_\delta(\operatorname{Re}\Delta\eta_T)+\ell_\delta(\operatorname{Im}\Delta\eta_T)\bigr],
 &\quad \mathcal L_\mu
 &= \sum_{T\in\mathcal F}|T|\,|\widehat\mu_T - \mu_{\mathrm{ref},T}|^2, \\[-2pt]
 \mathcal L_{\mathrm{pde}}
 &= \frac{1}{\sum_{T\in\mathcal F}\omega_T}\sum_{s\in\{+,-\}}\sum_{T\in\mathcal F_s}\omega_T\bigl|\partial_{\bar z}w_{\mathrm{ref},T}^s - \widehat\mu_T^s\partial_z w_{\mathrm{ref},T}^s\bigr|^2,
 &\quad \mathcal L_{\mathrm{sm}}
 &= \frac{1}{|\mathcal E_{\mathcal F}|}\sum_{T\sim T'}|\widehat\eta_T - \widehat\eta_{T'}|.
\end{aligned}
\]
The landmark loss \(\mathcal L_{\mathrm{lm}}\) penalizes geodesic prediction error and learns a confidence for each predicted landmark. For a fixed nonzero error \(e_k\), the confidence term \(\widehat\alpha_k e_k^2-\log\widehat\alpha_k\) is minimized over positive confidences at \(\widehat\alpha_k=1/e_k^2\), so smaller errors favor higher confidence. The latent loss \(\mathcal L_{\mathrm{lat}}\) adds the Huber penalties \(\ell_\delta\) on the real and imaginary parts of the latent error \(\Delta\eta_T\). The coefficient loss \(\mathcal L_\mu\) compares the corresponding Beltrami coefficients. Both losses weight each face by its area \(|T|\).
The PDE loss \(\mathcal L_{\mathrm{pde}}\) measures the Beltrami residual of the reference map under the predicted coefficients. Here \(\mathcal F_s\) is the face set of chart \(s\in\{+,-\}\), and \(w_{\mathrm{ref},T}^s\) represents \(W_{\mathrm{ref}}\) on face \(T\) in the stereographic coordinates of chart \(s\). The weight \(\omega_T=|T|(1+2(1-\bar M_T))\), with \(\bar M_T\) the mean of the aligned visibility mask at the three vertices of \(T\), gives more weight to faces with lower visibility. The smoothness loss \(\mathcal L_{\mathrm{sm}}\) penalizes differences between predicted latent values on adjacent faces.

\paragraph{Two-chart welding and refinement}
Passing \(\widehat\mu\) and landmarks \(\{(p_k,\widehat q_k,w_k)\}\) to Problem~\eqref{problem:discrete-soft-lsqc} and Algorithm~\ref{alg:soft-welding-reconstruction} yields a quasiconformal homeomorphism \(W_{\mathrm{weld}}:V\to\mathbb S^2\). Lastly, we refine the map using the observed cortical features. Write \(W(u)=\exp_{W_{\mathrm{weld}}}(u)\) (\(u:V\to T\mathbb S^2\)) and minimize
\[
 \mathcal E_{\mathrm{ref}}(u)
 =
 L_{\mathrm{corr}}(\widetilde I\!\circ\! W(u),T_{\mathrm{sc}};w_u)
 +\lambda_{\mathrm{reg}}\!\sum_{(v,v')\in\mathcal E}\!\|u(v)-u(v')\|_2^2
 +\lambda_{\mathrm{anc}}\!\sum_{v\in V}(m_v-w_u(v))\|u(v)\|_2^2.
\]
The three terms match visible features via \(w_u(v)=m_v\widetilde M(W(u)(v))\), smooth \(u\) over \(\mathcal E\), and anchor unobserved vertices near \(W_{\mathrm{weld}}\). From \(u=0\), \(30\) backtracking steps keep \(\det(W(u)|_T)>0\) (\(\forall T\in\mathcal F\)), giving \(W=W(u)\) and \(f^\star=M_{\theta_A}\circ W\).

\paragraph{Multi-atlas parcellation and sulcal transfer}
On \((V_{\mathrm{nat}},\mathcal F_{\mathrm{nat}})\), multi-atlas transfer \cite{fischl2004automatically,sabuncu2010generative,wang2012multi,klein2017mindboggling} uses \(A\) atlases \(\{(L_a,F_a,\{\gamma_{a,c}\})\}_{a=1}^A\): \(q(v)=(f^\star)^{-1}(v)\) fuses parcels, and \(\widehat\gamma_c(s)=f^\star(\gamma_c(s))\) maps consensus sulci (Section~\ref{supp:cortical-implementation}). Section~\ref{subsec:cortical-experiments} uses the same transfer protocol (Algorithm~\ref{alg:conditional-sbt-cortical}) for all registration methods so that performance differences reflect registration accuracy.

\capstartfalse
\begin{figure}[t]
{\small\linespread{0.92}\selectfont
\refstepcounter{breakablealgorithm}\label{alg:conditional-sbt-cortical}%
\noindent\rule{\linewidth}{0.4pt}\par
\noindent\textbf{Algorithm~\thebreakablealgorithm}\quad SBT-Reg cortical registration and multi-atlas transfer\par
\noindent\rule{\linewidth}{0.4pt}\par
\begin{algorithmic}[1]
\Require Subject \((V_{\mathrm{nat}},\mathcal F_{\mathrm{nat}}),I_{\mathrm{sc}},M\); template \((V,\mathcal F)\); atlases \(\{(L_a,F_a,\{\gamma_{a,c}\})\}_{a=1}^A\).
\Ensure Fold-free bijection \(f^\star:V\to\mathbb S^2_{\mathrm{subj}}\), parcellation \(\widehat L\), and sulcal curves \(\{\widehat\gamma_c\}_{c=1}^{N_c}\).
\State Compute \(I_{\mathrm{sc}}^{(\sigma)}\) on \(\Omega_{\mathrm{vis}}\), fit M\"obius map \(\theta_A\) via \eqref{eq:visible-mobius-fit}, and pull back \((\widetilde I,\widetilde M)\).
\State Stack \(8\) input channels on \(\mathrm{ico5}\); predict \(\widehat\mu\subset\mathbb D_{r_{\max}}\) via \eqref{eq:bounded-hyperbolic-mu} and \(\{(p_k,\widehat q_k,\widehat\alpha_k)\}\).
\State Weld \(W_{\mathrm{weld}}\) via Algorithm~\ref{alg:soft-welding-reconstruction}, minimize \(\mathcal E_{\mathrm{ref}}(u)\) (\(30\) steps) for \(W\), and set \(f^\star=M_{\theta_A}\circ W\).
\State Set \(q=(f^\star)^{-1}|_{V_{\mathrm{nat}}}\), fuse \(\widehat L\) via \eqref{eq:multiatlas-posterior}, and map \(\widehat\gamma_c(s)=f^\star(\gamma_c(s))\) (Section~\ref{supp:cortical-implementation}).
\end{algorithmic}
\noindent\rule{\linewidth}{0.4pt}
}
\end{figure}
\capstarttrue

\section{Experiments}
\label{sec:experiments}

Unless stated otherwise, map accuracy is measured by the vertexwise spherical
geodesic error between a reference map \(R\) and its reconstruction
\(\widehat R\),
\[
e_i=\arccos\!\left(\operatorname{clamp}
\left(R_i^{\mathsf T}\widehat R_i,-1,1\right)\right).
\]
For each map, P95 is the 95th percentile of its vertexwise errors.  Local
distortion agreement is measured facewise by
\(|\Delta\mu|=|\mu(\widehat R)-\mu(R)|\). Faces with nonpositive orientation
relative to the source mesh are counted as flips.
\subsection{Validation of the two-chart spherical QC welding algorithm}
\label{subsec:two-chart-validation}

We first validate the reconstruction algorithm.  All tests use an icosahedral
sphere with 10,242 vertices and 20,480 faces.  For a reference homeomorphism
\(F_{\mathrm{ref}}\), we compute its chartwise Beltrami coefficient associated
with the selected cut, impose three landmark pairs
\((p_i,F_{\mathrm{ref}}(p_i))\) to fix the M\"obius freedom, and reconstruct
the map.  We examine whether the reconstruction is independent of the cut and
three-point normalization choices and whether it accurately recovers
\(F_{\mathrm{ref}}\).

\paragraph{Experiment 1: Cut and normalization invariance}
We use a smooth localized-twist homeomorphism with measured
\(\max_T|\mu_{\mathrm{actual}}(T)|=0.5694\).  We reconstruct it using six
great-circle cuts and six sets of well-separated points for three-point
normalization.  In every case, the prescribed images of selected three landmark points are given by
\(F_{\mathrm{ref}}\), so the constraints fix only the spherical M\"obius
freedom.

\begin{figure}[!htb]
    \centering
    \includegraphics[width=.8\textwidth]{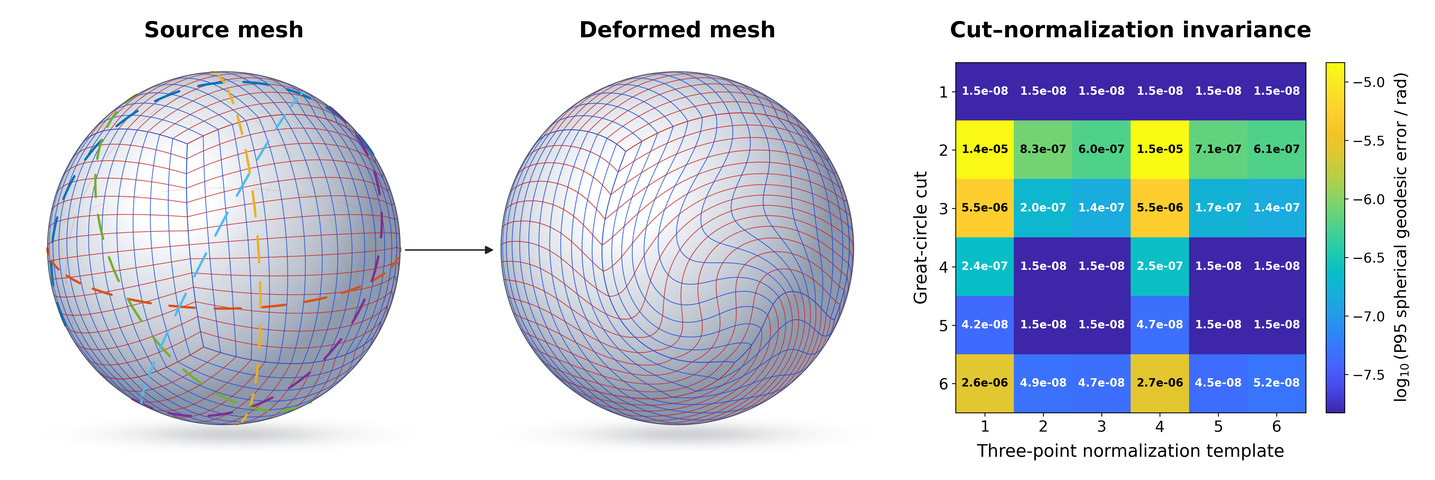}
    \caption{Reconstruction under six great-circle cuts and six three-point
    normalizations.  Left: source parameter grid and the six cuts (colored
    dashed curves).  Middle: the smooth reference deformation.  Right: P95
    spherical geodesic reconstruction error (radians) for each
    cut--normalization pair; the color scale is logarithmic.  All 36
    reconstructions satisfy the landmark constraints to numerical precision
    and contain no flipped faces.}
    \label{fig:section61-cut-normalization}
\end{figure}

All 36 reconstructions are bijective, with no flipped faces.  The largest P95
map error is \(1.67\times10^{-5}\) radians, and the largest landmark mismatch
is \(2.11\times10^{-8}\) radians.  Figure~\ref{fig:section61-cut-normalization}
shows the reference deformation and the reconstruction errors for all cut and normalization choices.  The errors remain small throughout the matrix, indicating that the reconstructed map is stable under both choices.

\paragraph{Experiment 2: Coverage across distortion levels}
We next evaluate reconstruction over five groups of smooth
orientation-preserving spherical homeomorphisms, each containing 100 test
maps.  The groups are determined by the measured maximum Beltrami distortion
of the reference maps.  Table~\ref{tab:section61-synthetic} reports
reconstruction accuracy, distortion agreement, and topology preservation.
Across all 500 maps, no flipped face occurs.  Even in the highest-distortion
group, the P95 map error remains below \(2.71\times10^{-3}\) radians and the
P95 Beltrami discrepancy is below \(1.50\times10^{-3}\).

\begin{table}[!htbp]
\centering
\caption{Reconstruction over spherical homeomorphisms.  Each row
contains 100 test maps.  The P95 columns report the 95th percentiles,
over maps in each group, of the corresponding per-map P95 errors.}
\label{tab:section61-synthetic}
\scriptsize
\renewcommand{\arraystretch}{0.90}
\begin{tabular}{c c c c c}
\toprule
Measured $\max|\mu|$ & Mean map error (rad) & P95 map error (rad) & P95 $|\Delta\mu|$ & Flips \\
\midrule
$[0,0.2)$ & $3.11\times10^{-7}$ & $2.97\times10^{-6}$ & $3.48\times10^{-8}$ & 0 \\
$[0.2,0.4)$ & $5.18\times10^{-7}$ & $4.69\times10^{-6}$ & $5.62\times10^{-8}$ & 0 \\
$[0.4,0.6)$ & $1.05\times10^{-4}$ & $7.79\times10^{-4}$ & $8.72\times10^{-4}$ & 0 \\
$[0.6,0.8)$ & $1.06\times10^{-4}$ & $7.43\times10^{-4}$ & $9.35\times10^{-4}$ & 0 \\
$[0.8,0.9)$ & $1.08\times10^{-4}$ & $7.20\times10^{-4}$ & $9.72\times10^{-4}$ & 0 \\
\bottomrule
\end{tabular}
\end{table}

\subsection{Compression of spherical homeomorphisms by Fourier transform on the latent Beltrami coefficients}
\label{subsec:compression-freesurfer}

We evaluate our SBT compression scheme against a polar-coordinate baseline at matched total byte budgets. Given source mesh \((V_0,F)\) and target bijection \(f\), the polar-coordinate baseline stores the same rigid alignment rotation, encodes polar-angle differences and wrapped azimuthal displacements by DCT--DFT truncation, and maps decoded angles onto \(\mathbb S^2\). Throughout this subsection, payloads are reported in kibibytes (\(1\,\mathrm{KiB}=1{,}024\,\mathrm{bytes}\)) and spherical geodesic errors in degrees (\(^\circ\)).

\begin{figure}[!htb]
    \centering
    \includegraphics[width=.7\textwidth]{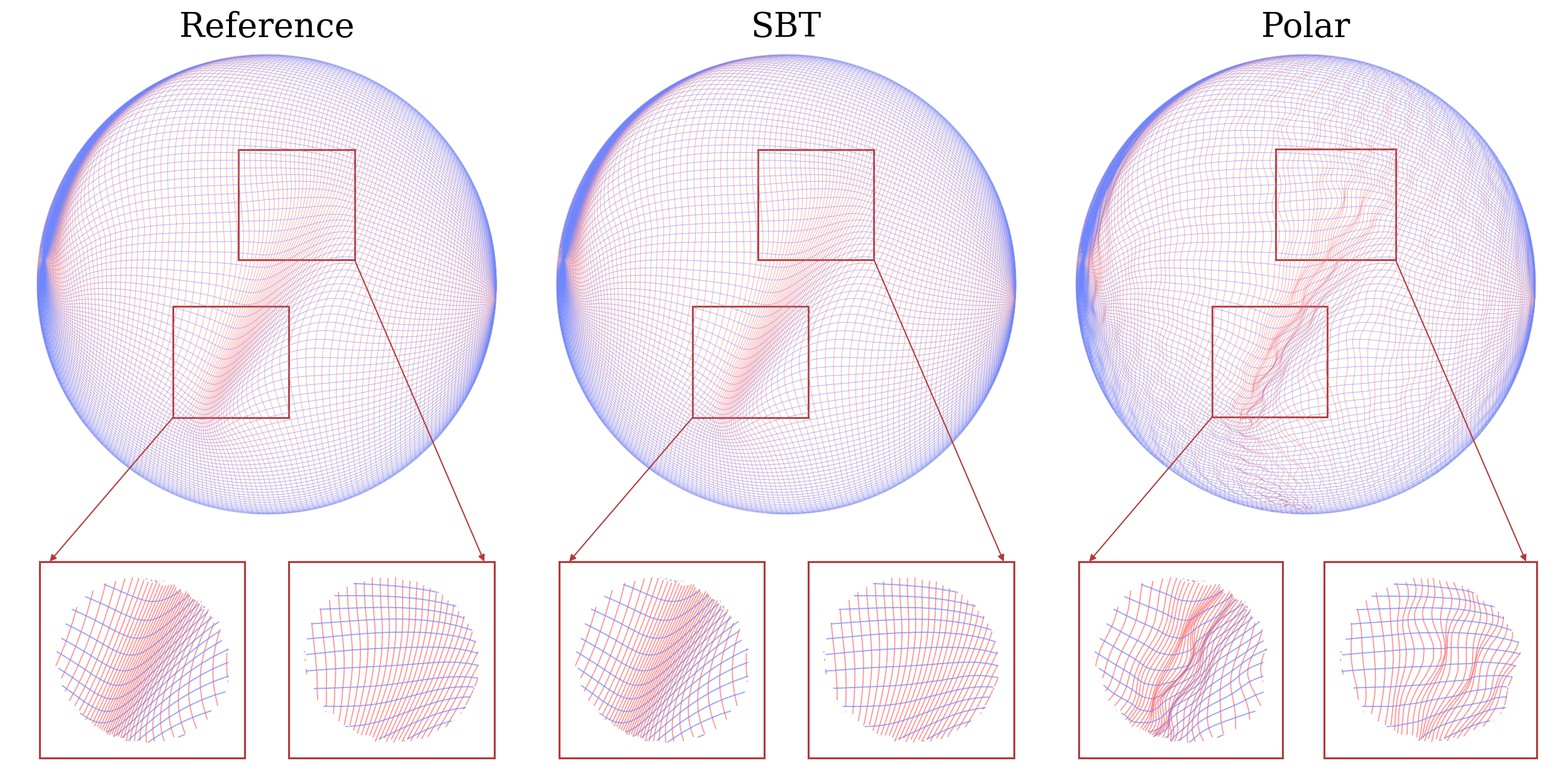}
    \caption{High-distortion synthetic compression at a matched \(48\,\mathrm{KiB}\) payload. Columns show the reference map, SBT reconstruction, and polar-coordinate reconstruction, with two magnified regions below each sphere. SBT preserves the reference triangulation with zero flipped faces, whereas Polar introduces extra distortion and \(1{,}455\) flipped faces.}
    \label{fig:compression-synthetic}
\end{figure}

\paragraph{Experiment 3: High-distortion stress test}
We first test a synthetic map generated from a continuous Beltrami field on an icosahedral sphere with \(163{,}842\) vertices and \(327{,}680\) faces (\(1{,}920\,\mathrm{KiB}\approx 1.88\,\mathrm{MiB}\) in single-precision target coordinates at \(12\) bytes per vertex; maximum \(|\mu|\) equal to \(0.860300\)). Figure~\ref{fig:compression-synthetic} compares both reconstructions at a matched \(48\,\mathrm{KiB}\) payload (\(2.5\%\) of the original size): SBT preserves the reference mesh triangulation inside both magnified high-distortion regions with zero flipped faces, mean geodesic error \(0.010^\circ\) (\(\mathrm{P95}=0.025^\circ\)), and mean \(|\Delta\mu|=0.0038\), whereas Polar introduces obvious shearing and extra distortion, yielding \(0.236^\circ\) mean error (\(\mathrm{P95}=0.589^\circ\)), mean \(|\Delta\mu|=0.1285\), and \(1{,}455\) flipped faces. Across all five synthetic payloads from \(1\) to \(48\,\mathrm{KiB}\) (Supplementary Section~\ref{supp:rd-full-cohort}), SBT remains fold-free and achieves \(0.160^\circ\) mean error already at \(1\,\mathrm{KiB}\) (\(0.05\%\) of uncompressed size), outperforming Polar even at \(48\,\mathrm{KiB}\) (Polar at \(1\,\mathrm{KiB}\) yields \(2.562^\circ\) and \(4{,}685\) flips).

\paragraph{Experiment 4: Full-cohort compression fidelity}
We next compare both methods across \(698\) ADNI hemisphere registration maps (\(380\) subjects; \(72{,}508\)--\(161{,}470\) vertices, mean \(126{,}281\)) from FreeSurfer \cite{weiner2010alzheimer,fischl2012freesurfer}, without any exclusion, at eight payloads from \(1\) to \(192\,\mathrm{KiB}\). Relative to uncompressed single-precision target coordinates (\(850\)--\(1{,}892\,\mathrm{KiB}\), mean \(1{,}480\,\mathrm{KiB}\approx 1.45\,\mathrm{MiB}\)), these budgets correspond to \(0.07\%\)--\(13.0\%\) of original size. Following Section~\ref{sec:experiments}, we report cohort averages of per-map mean and \(\mathrm{P95}\) geodesic errors, mean local distortion discrepancy \(|\Delta\mu|\), and relative triangle flip counts.

\begin{figure}[!htb]
    \centering
    \includegraphics[width=.98\textwidth]{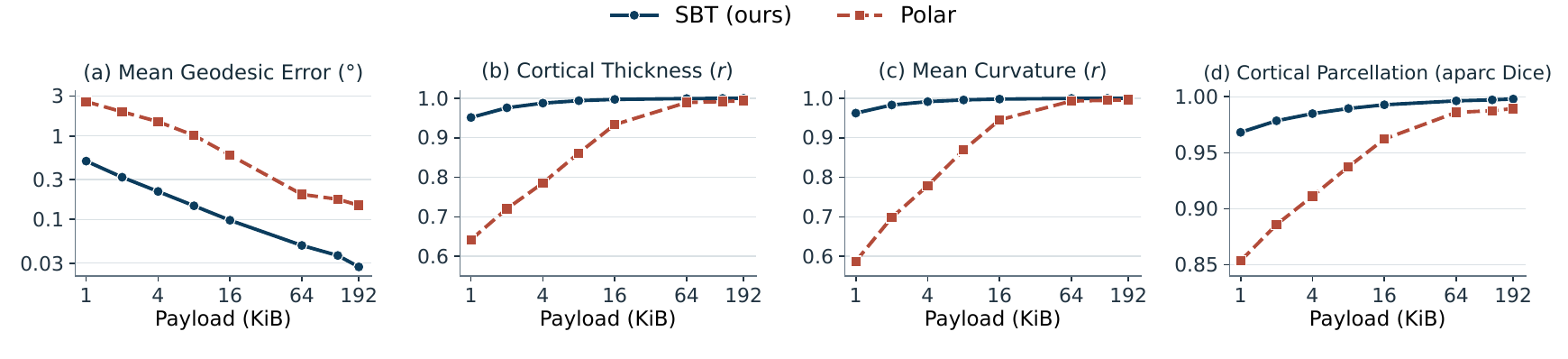}
    \caption{Multi-rate compression comparison across all \(698\) ADNI hemispheres (\(1\)--\(192\,\mathrm{KiB}\)). Panels show (a)~mean geodesic error in degrees, (b)~cortical thickness correlation \(r\), (c)~mean curvature correlation \(r\), and (d)~mean \textit{aparc} Dice.}
    \label{fig:compression-multirate}
\end{figure}

Table~\ref{tab:compression-cohort-values} reports cohort means at six representative payloads from \(1\) to \(192\,\mathrm{KiB}\), and Figure~\ref{fig:compression-multirate} plots the full eight-rate curves (the complete table including the statistics across eight rates is in Supplementary Section~\ref{supp:rd-full-cohort}). Three consistent findings emerge across the cohort.

First, SBT outperforms Polar in both mean geodesic error and \textit{aparc} Dice on every single hemisphere (\(698/698\)) at all eight payloads, and improves strictly monotonically across all \(698/698\) hemispheres in mean/\(\mathrm{P95}\) geodesic error, mean \(|\Delta\mu|\), cortical thickness correlation \(r\) (Pearson correlation with the uncompressed-map transfer), sulcal depth \(r\), and \textit{aparc} Dice, whereas Polar exhibits non-monotonic degradation above \(64\,\mathrm{KiB}\) (\(143/698\) hemispheres in mean geodesic error and \(184/698\) in \textit{aparc} Dice).

Second, in cohort means, SBT at \(1\,\mathrm{KiB}\) (\(0.500^\circ\), \(0.9682\) Dice) already outperforms Polar at \(16\,\mathrm{KiB}\) (\(0.590^\circ\), \(0.9622\) Dice), and SBT at \(8\,\mathrm{KiB}\) (\(0.146^\circ\) mean, \(0.350^\circ\) \(\mathrm{P95}\), \(0.9895\) Dice, \(0\) flips) matches or surpasses Polar at \(192\,\mathrm{KiB}\) (\(0.148^\circ\) mean, \(0.419^\circ\) \(\mathrm{P95}\), \(0.9893\) Dice, mean \(172.85\) flips), achieving \(16\times\)--\(24\times\) payload savings; above \(64\,\mathrm{KiB}\), excess capacity beyond all \(33{,}024\) unindexed modes converts into interior anchors \(A\), further halving error by \(192\,\mathrm{KiB}\).

Third, SBT produces zero flipped faces at every tested payload from \(1\) to \(192\,\mathrm{KiB}\) (\(5{,}584\) reconstructions), whereas Polar averages \(68.0\) to \(442.0\) flipped faces per hemisphere across all subjects at every payload (Supplementary Section~\ref{supp:rd-full-cohort}).

\begin{table}[!htbp]
\centering
\caption{Compression fidelity and cortical transfer across all \(698\) ADNI hemispheres (\(380\) subjects; \(1\,\mathrm{KiB}=1{,}024\,\mathrm{bytes}\)). Values are cohort means at six representative payloads. Boldface marks better accuracy or fewer relative flips.}
\label{tab:compression-cohort-values}
\scriptsize
\setlength{\tabcolsep}{3.0pt}
\begin{tabular}{@{}rlrrrrrrr@{}}
\toprule
\shortstack{Payload\\(KiB)} & Method & Mean ($^\circ$) & P95 ($^\circ$) & Mean $|\Delta\mu|$ & \shortstack{Mean\\flips} & Thick $r$ & Curv $r$ & \textit{aparc} Dice \\
\midrule
1 & SBT & \textbf{0.5003} & \textbf{1.1063} & \textbf{0.11249} & \textbf{0} & \textbf{0.95116} & \textbf{0.96217} & \textbf{0.96820} \\
1 & Polar & 2.5786 & 6.2662 & 0.19312 & 67.98 & 0.64208 & 0.58744 & 0.85354 \\
\midrule
4 & SBT & \textbf{0.2166} & \textbf{0.5011} & \textbf{0.09383} & \textbf{0} & \textbf{0.98747} & \textbf{0.99129} & \textbf{0.98489} \\
4 & Polar & 1.4843 & 3.8737 & 0.20815 & 344.55 & 0.78551 & 0.77865 & 0.91129 \\
\midrule
8 & SBT & \textbf{0.1457} & \textbf{0.3504} & \textbf{0.08368} & \textbf{0} & \textbf{0.99371} & \textbf{0.99560} & \textbf{0.98945} \\
8 & Polar & 1.0146 & 2.8131 & 0.19613 & 442.04 & 0.86120 & 0.86895 & 0.93746 \\
\midrule
16 & SBT & \textbf{0.0979} & \textbf{0.2457} & \textbf{0.07280} & \textbf{0} & \textbf{0.99688} & \textbf{0.99777} & \textbf{0.99276} \\
16 & Polar & 0.5905 & 1.6017 & 0.17031 & 345.72 & 0.93326 & 0.94509 & 0.96222 \\
\midrule
64 & SBT & \textbf{0.0489} & \textbf{0.1351} & \textbf{0.05492} & \textbf{0} & \textbf{0.99908} & \textbf{0.99934} & \textbf{0.99627} \\
64 & Polar & 0.1997 & 0.5141 & 0.12274 & 184.12 & 0.98915 & 0.99287 & 0.98598 \\
\midrule
192 & SBT & \textbf{0.0271} & \textbf{0.0860} & \textbf{0.04389} & \textbf{0} & \textbf{0.99966} & \textbf{0.99979} & \textbf{0.99792} \\
192 & Polar & 0.1478 & 0.4194 & 0.13524 & 172.85 & 0.99364 & 0.99597 & 0.98935 \\
\bottomrule
\end{tabular}

\end{table}

\begin{figure}[!htb]
    \centering
    \includegraphics[width=.80\textwidth]{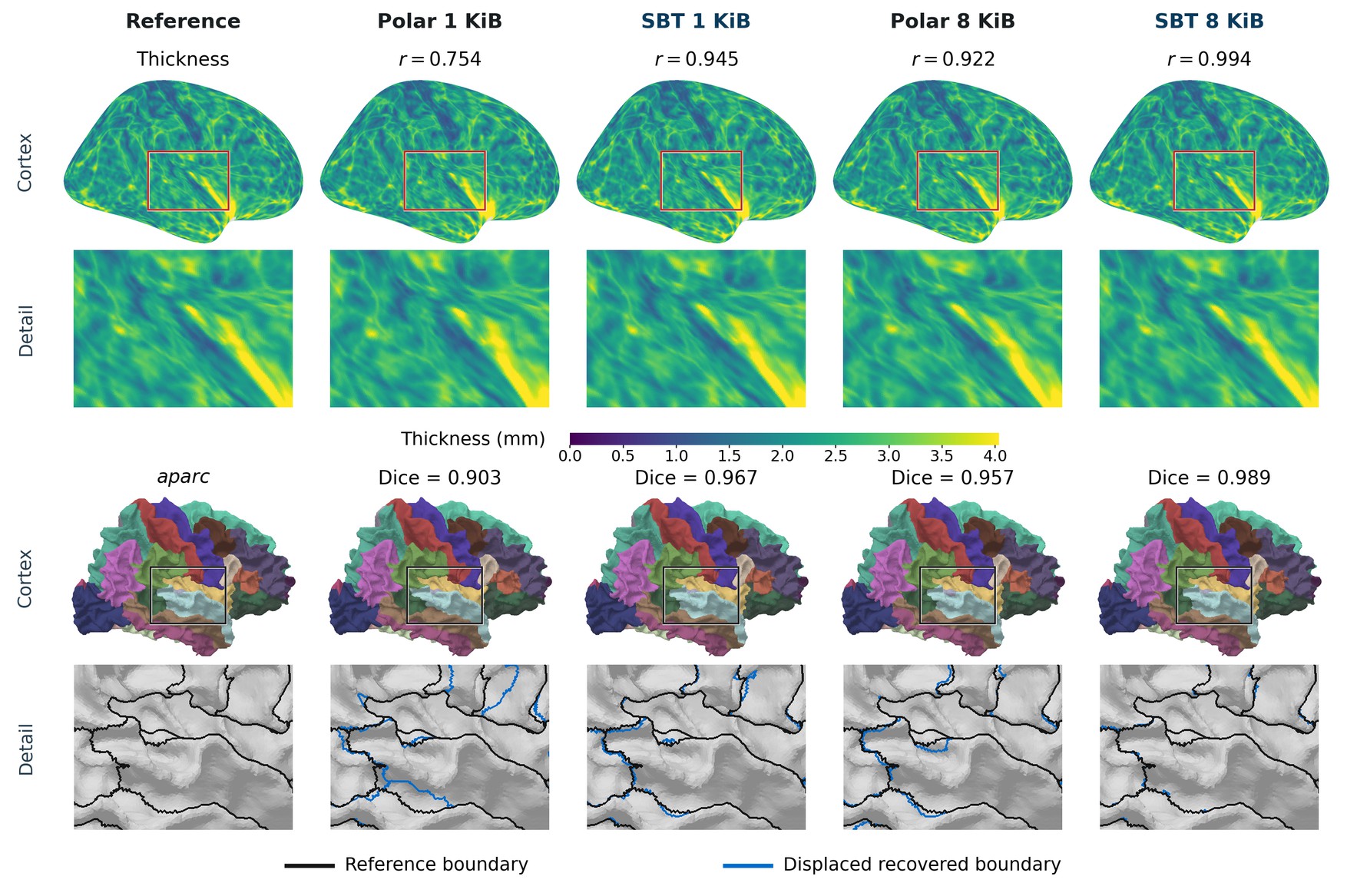}
    \caption{Representative cortical thickness and \textit{aparc} parcellation transfer on one right hemisphere at \(1\) and \(8\,\mathrm{KiB}\), with magnified ROIs below each cortex. In close-ups, black curves mark reference boundaries and blue curves mark displaced recovered boundaries.}
    \label{fig:compression-representative}
\end{figure}

\paragraph{Experiment 5: Cortical data transfer after compression}
To verify whether map compression preserves downstream neuroanatomical analyses, we compare feature and parcellation transfers against each hemisphere's uncompressed reference map across all \(698\) hemispheres. We project native cortical thickness, sulcal depth, and mean curvature onto the FreeSurfer fsaverage template by spherical barycentric interpolation and evaluate Pearson correlation \(r\), and pull back fsaverage \textit{aparc} labels to native vertices by nearest-neighbor lookup to evaluate mean parcel Dice. As summarized in Table~\ref{tab:compression-cohort-values} and Figure~\ref{fig:compression-multirate}(b--d), SBT consistently better preserves morphometric patterns and parcel boundaries across all rates. Figure~\ref{fig:compression-representative} shows a representative right hemisphere at \(1\) and \(8\,\mathrm{KiB}\): SBT achieves thickness \(r=0.945\) and \textit{aparc} Dice \(=0.967\) at \(1\,\mathrm{KiB}\), rising to \(r=0.994\) and Dice \(=0.989\) at \(8\,\mathrm{KiB}\) with zero flipped faces (versus \(r=0.754\) and \(0.922\), Dice \(=0.903\) and \(0.957\), and \(17\) and \(36\) flips for Polar), avoiding Polar's texture blurring and boundary shifts highlighted in blue. The full montage across all scalars and medial views appears in Supplementary Figure~\ref{fig:supp-compression-full-1-8k}.

\subsection{Cortical registration, multi-atlas parcellation, and sulcal landmark tagging}
\label{subsec:cortical-experiments}

\paragraph{Cohorts, protocol, and baselines}
We use three public cohorts (Section~\ref{supp:cortical-implementation}):
(i) \emph{ADNI} \cite{weiner2010alzheimer}: \(547\) hemispheres (\(502\) training, \(45\) validation) and \(74\) test hemispheres without manual DKT31 labels, where each test hemisphere has a registration by FreeSurfer \cite{fischl2012freesurfer} \(f_{\mathrm{ref}}:\mathbb S^2\to\mathbb S^2\) that serves as reference to measure flips and area-weighted mean spherical geodesic error \(d_{\mathbb S^2}(f^\star(u),f_{\mathrm{ref}}(u))\) (in degrees) over all \(u\in\mathbb S^2\) (AllGeo) and over \(\{u\in\mathbb S^2:f_{\mathrm{ref}}(u)\in\Omega_{\mathrm{mask}}\}\) (MaskGeo);
(ii) \emph{OASIS-TRT-20} \cite{marcus2010open,klein2012101}: \(40\) hemispheres registered to the template sphere to form the multi-atlas bank of manual DKT31 (\(31\)-parcel) labels and \(N_c=9\) primary sulci; and
(iii) \emph{Kirby/MMRR-21} \cite{landman2011multi,klein2012101}: \(40\) hemispheres (\(117\text{k}\)--\(146\text{k}\) vertices; \(8\) validation, \(32\) test), where evaluation directly uses expert manual DKT31 labels and primary sulcal landmarks on each native mesh as ground truth to measure AllDice, MaskDice, and sulcal error (\(\mathrm{mm}\)).
Baselines are Unregistered, Masked-Mob6 (\(\mu\equiv 0\)), Spherical Demons \cite{yeo2010spherical}, newMSM \cite{robinson2014msm,robinson2018multimodal}, deep-learning S3Reg \cite{zhao2021s3reg}, and Direct Graph U-Net \cite{zhao2019spherical}. S3Reg and Direct Graph U-Net share the same training split, initial M\"obius alignment, and masking as SBT-Reg.
For \(\Omega_{\mathrm{mask}}\neq\emptyset\), data terms in Spherical Demons, newMSM, and S3Reg use \(\Omega_{\mathrm{vis}}\) (cost-function masking \cite{brett2001spatial}) with global regularization.

\begin{figure}[!p]
    \centering
    \includegraphics[width=.89\textwidth]{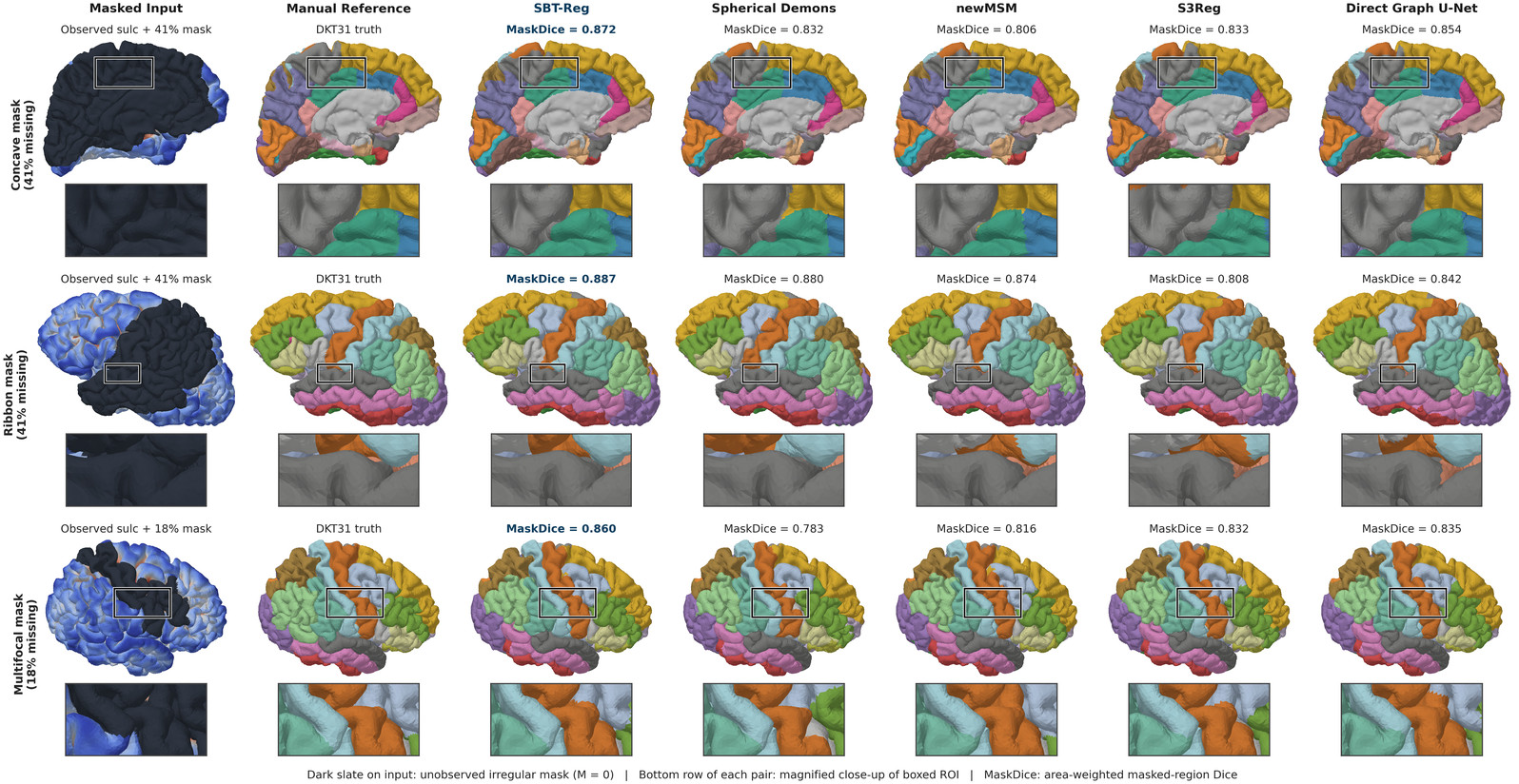}
    \caption{Native DKT31 cortical parcellation on MMRR-21 test hemispheres across three \(\mathrm{Haar}(\mathrm{SO}(3))\) irregular mask shapes: a concave mask (\(41\%\) missing, top), a ribbon mask (\(41\%\) missing, middle), and a multifocal mask (\(18\%\) missing, bottom), comparing SBT-Reg against Spherical Demons, newMSM, S3Reg, and Direct Graph U-Net. Each row pair shows the full native cortex and a magnified close-up of the boxed region; column~1 displays observed sulcal depth with unobserved cortex shaded dark slate (\(M=0\)).}
    \label{fig:cortical-irregular-gallery}
    \smallskip
    \includegraphics[width=.89\textwidth]{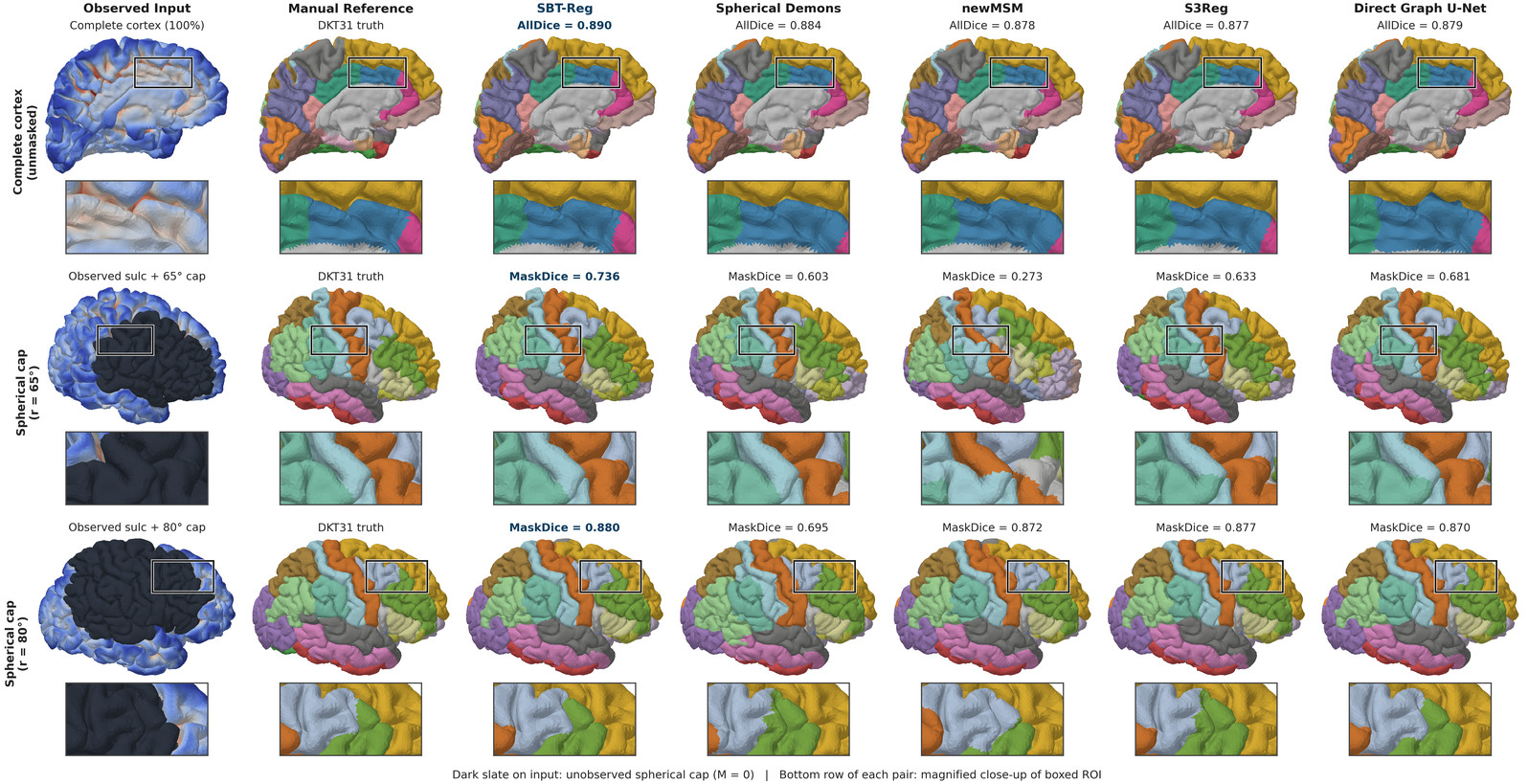}
    \caption{Native DKT31 cortical parcellation on MMRR-21 test hemispheres across an unmasked complete cortex (top) and spherical-cap masks of radii \(r=65^\circ\) (middle) and \(r=80^\circ\) (bottom) across SBT-Reg and all competing baselines, paired with magnified close-ups of the boxed regions.}
    \label{fig:cortical-complete-caps-gallery}
\end{figure}

\begin{table}[!t]
\centering
\caption{Test evaluation on complete hemispheres (\(32\) MMRR-21, \(74\) ADNI) and partially masked hemispheres (\(318\) irregular masks across \(18\%\)--\(41\%\) area and \(318\) spherical caps across \(r\in\{50^\circ,65^\circ,80^\circ\}\); \(192\) MMRR-21, \(444\) ADNI). MaskDice gives area-weighted (macro) Dice; AllGeo / MaskGeo are ADNI geodesic errors; Flips is total flipped triangles; Time is mean runtime (s). Dashes (---) denote not applicable (no masked region in the complete setting, no runtime for Unregistered, and no explicit spherical mapping or sulcal-curve transfer for Direct Graph U-Net, where sulcal error, map geodesic error, and flips are undefined).}
\label{tab:cortical-test-main}
\scriptsize
\renewcommand{\arraystretch}{0.82}
\setlength{\tabcolsep}{2.5pt}
\begin{tabular}{l c c c c c c}
\toprule
Method & \shortstack{AllDice\\$\uparrow$} & \shortstack{MaskDice\\(Area / Macro) $\uparrow$} & \shortstack{Sulcal All /\\Mask (mm) $\downarrow$} & \shortstack{ADNI AllGeo /\\MaskGeo ($^\circ$) $\downarrow$} & \shortstack{Flips\\$\downarrow$} & \shortstack{Time\\(s) $\downarrow$} \\
\midrule
\multicolumn{7}{l}{\emph{Complete cortical hemispheres (\(\Omega_{\mathrm{mask}}=\emptyset\); \(32\) MMRR-21 + \(74\) ADNI test hemispheres)}} \\
Unregistered & 0.5519 & --- & 8.087 / --- & 11.082 / --- & 0 & --- \\
Masked-Mob6 (\(\mu\equiv 0\)) & 0.8223 & --- & 3.532 / --- & 2.983 / --- & 0 & 5.48 \\
Direct Graph U-Net \cite{zhao2019spherical} & 0.8572 & --- & --- & --- & --- & \textbf{0.29} \\
newMSM \cite{robinson2018multimodal} & 0.8419 & --- & 3.124 / --- & 1.852 / --- & 0 & 449.8 \\
S3Reg \cite{zhao2021s3reg} & 0.8598 & --- & 2.725 / --- & 1.270 / --- & 4 & \textbf{0.29} \\
Spherical Demons \cite{yeo2010spherical} & 0.8647 & --- & 2.702 / --- & 1.467 / --- & 0 & 69.5 \\
\textbf{SBT-Reg} & \textbf{0.8674} & --- & \textbf{2.640} / --- & \textbf{0.778} / --- & \textbf{0} & 0.37 \\
\midrule
\multicolumn{7}{l}{\emph{Partially masked hemispheres (\(318\) irregular + \(318\) caps; \(192\) MMRR-21 + \(444\) ADNI conditions)}} \\
Masked-Mob6 (\(\mu\equiv 0\)) & 0.8109 & 0.8175 (0.6946) & 3.783 / 4.082 & 3.220 / 3.900 & 0 & 6.91 \\
Direct Graph U-Net \cite{zhao2019spherical} & 0.8431 & 0.8368 (0.7301) & --- & --- & --- & 0.29 \\
newMSM \cite{robinson2018multimodal} & 0.8294 & 0.8182 (0.7036) & 3.404 / 4.111 & 2.681 / 4.044 & 0 & 625.3 \\
S3Reg \cite{zhao2021s3reg} & 0.8363 & 0.8232 (0.7052) & 3.082 / 3.724 & 2.108 / 3.594 & 52 & \textbf{0.28} \\
Spherical Demons \cite{yeo2010spherical} & 0.8381 & 0.8090 (0.6786) & 3.230 / 4.226 & 2.656 / 4.679 & 0 & 86.3 \\
\textbf{SBT-Reg} & \textbf{0.8550} & \textbf{0.8489 (0.7401)} & \textbf{2.848 / 3.243} & \textbf{1.356 / 2.460} & \textbf{0} & 0.37 \\
\bottomrule
\end{tabular}
\end{table}

\begin{figure}[!t]
    \centering
    \includegraphics[width=.68\textwidth]{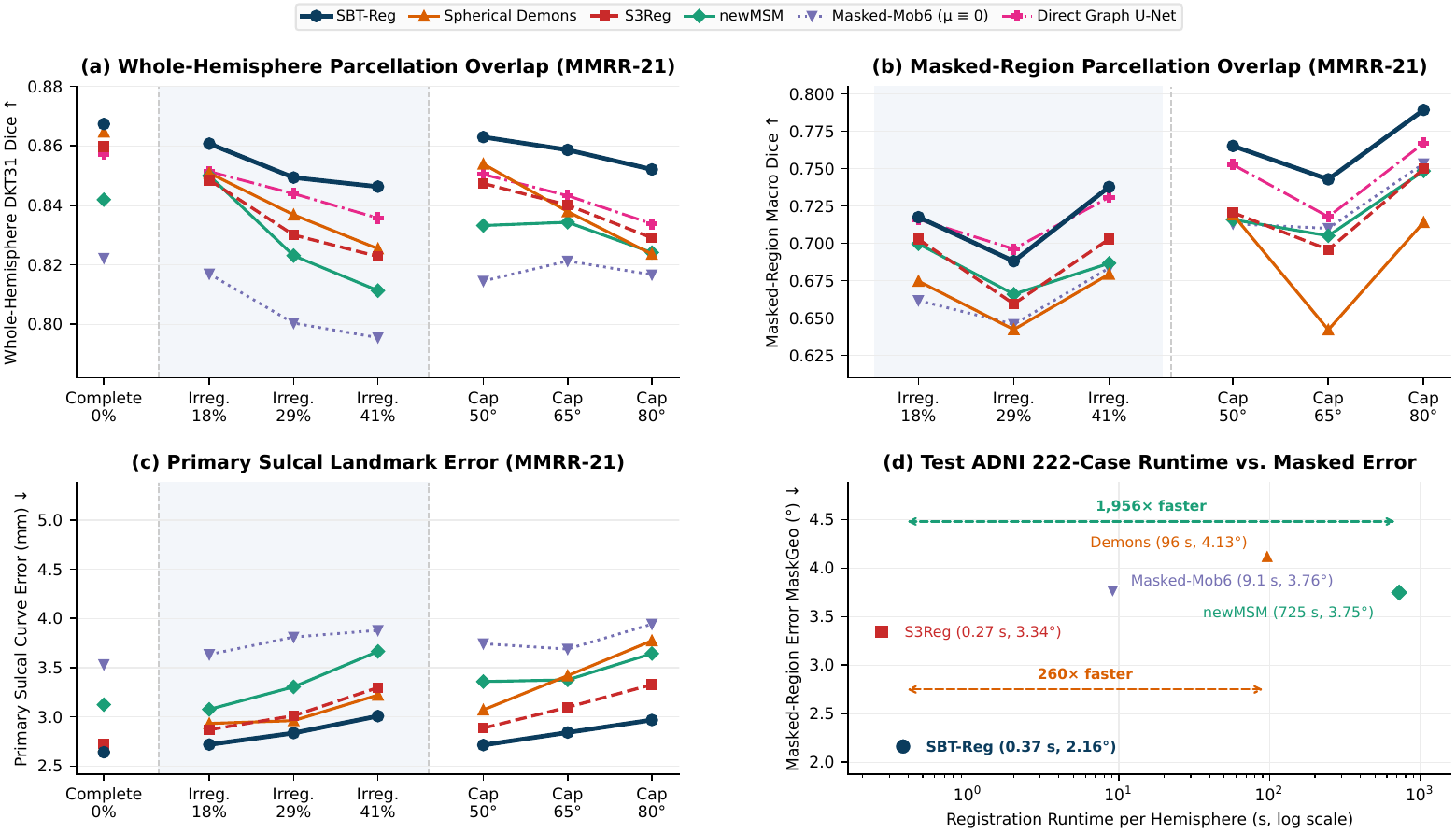}
    \caption{Quantitative summary on MMRR-21 ((a)~AllDice, (b)~macro MaskDice, (c)~sulcal error) and \(222\) ADNI irregular masks ((d)~runtime versus MaskGeo).}
    \label{fig:cortical-quantitative-gains}
\end{figure}

To define parcellation metrics on \((V_{\mathrm{nat}},\mathcal F_{\mathrm{nat}})\) with vertex areas \(m_v=\frac13\sum_{T\in\mathcal F_{\mathrm{nat}}:\,v\in T}|T|\), let \(L_{\mathrm{gt}},\widehat L:V_{\mathrm{nat}}\to\{0,1,\dots,31\}\) denote the ground-truth and predicted DKT31 labels. For any vertex subset \(R\subseteq V_{\mathrm{nat}}\) and parcel \(\ell\in\{1,\dots,31\}\), we define the ground-truth, predicted, and overlap parcel areas together with the parcelwise Dice score as
\begin{align*}
 A_\ell^{\mathrm{gt}}(R)&=\sum_{v\in R}m_v\,\mathbb I[L_{\mathrm{gt}}(v)=\ell],
 &
 \widehat A_\ell(R)&=\sum_{v\in R}m_v\,\mathbb I[\widehat L(v)=\ell],\\
 A_\ell^{\cap}(R)&=\sum_{v\in R}m_v\,\mathbb I[L_{\mathrm{gt}}(v)=\ell,\,\widehat L(v)=\ell],
 &
 \operatorname{Dice}_\ell(R)&=\frac{2A_\ell^{\cap}(R)}{A_\ell^{\mathrm{gt}}(R)+\widehat A_\ell(R)},
\end{align*}
over the active parcel set \(\mathcal P(R)=\{\ell:A_\ell^{\mathrm{gt}}(R)+\widehat A_\ell(R)>0\}\). Evaluating on the whole cortex (\(R=V_{\mathrm{nat}}\)) and on the masked region (\(R=\Omega_{\mathrm{mask}}=\{v\in V_{\mathrm{nat}}:M(v)=0\}\), with \(\mathcal P_{\mathrm{m}}=\mathcal P(\Omega_{\mathrm{mask}})\)) yields
\begin{align*}
 \mathrm{AllDice}&=\frac{1}{|\mathcal P(V_{\mathrm{nat}})|}\sum_{\ell\in\mathcal P(V_{\mathrm{nat}})}\operatorname{Dice}_\ell(V_{\mathrm{nat}}),
 &
 \mathrm{MaskDice}_{\mathrm{macro}}&=\frac{1}{|\mathcal P_{\mathrm{m}}|}\sum_{\ell\in\mathcal P_{\mathrm{m}}}\operatorname{Dice}_\ell(\Omega_{\mathrm{mask}}),\\
 \mathrm{MaskDice}_{\mathrm{area}}&=\sum_{\ell\in\mathcal P_{\mathrm{m}}}w_\ell\,\operatorname{Dice}_\ell(\Omega_{\mathrm{mask}}),
 &
 w_\ell&=\frac{A_\ell^{\mathrm{gt}}(\Omega_{\mathrm{mask}})}{\sum_{j\in\mathcal P_{\mathrm{m}}}A_j^{\mathrm{gt}}(\Omega_{\mathrm{mask}})}.
\end{align*}

\paragraph{Experiment 6: Registration with complete and partially masked cortical data}
We evaluate SBT-Reg on \(106\) unmasked hemispheres (\(32\) from MMRR-21 and \(74\) from ADNI) and \(636\) partially masked cases. The masked cases are split equally between irregular masks and spherical caps; the masking protocol is described in Sections~\ref{supp:irregular-stratified}--\ref{supp:spherical-caps}.

Across all \(742\) registrations, SBT-Reg produced no flipped triangles. In comparison, S3Reg produced \(56\) flipped triangles across \(55\) registrations. On unmasked hemispheres, SBT-Reg achieved an AllDice of \(0.8674\), a sulcal error of \(2.640\,\mathrm{mm}\), and a mean geodesic error of \(0.778^\circ\) (Table~\ref{tab:cortical-test-main}).
Another question is how well the methods register regions where cortical features are missing. In the masked regions, SBT-Reg achieved a macro MaskDice of \(0.7401\) (area-weighted MaskDice \(0.8489\)) and a mean geodesic error of \(2.460^\circ\). Relative to S3Reg, there is an increase of \(0.0349\) in macro MaskDice and a reduction of \(1.134^\circ\) in geodesic error. SBT-Reg also achieved higher AllDice and MaskDice than Direct Graph U-Net and outperformed Spherical Demons and newMSM across these masked-region measures (Table~\ref{tab:cortical-test-main}).
Lastly, in terms of inference speed, SBT-Reg completed registration in under \(0.4\,\mathrm{s}\) while Spherical Demons took \(69.5\)--\(86.3\,\mathrm{s}\), and newMSM took \(449.8\)--\(625.3\,\mathrm{s}\).

\paragraph{Experiment 7: Robustness to mask size and shape}
We next examine how registration accuracy changes with the amount and shape of the missing cortex. Figure~\ref{fig:cortical-quantitative-gains}(a--c) shows the trends on MMRR-21, and Tables~\ref{tab:supp-irregular-by-tier}--\ref{tab:supp-spherical-caps} give the detailed results. On ADNI, as the irregular masks increase from \(18\%\) to \(41\%\) of the cortical surface, the masked-region geodesic error (MaskGeo) of SBT-Reg increases from \(1.920^\circ\) to \(2.438^\circ\), compared with \(3.007^\circ\) to \(3.687^\circ\) for S3Reg. At \(41\%\) masking, SBT-Reg achieves an area-weighted MaskDice of \(0.8354\) and a macro MaskDice of \(0.7377\). No triangle flips were observed for SBT-Reg in these tests.

The advantage is not limited to one mask shape. Across concave, ribbon, and multifocal masks, SBT-Reg improves area-weighted MaskDice by \(0.0204\)--\(0.0281\) over S3Reg and reduces MaskGeo by \(1.041^\circ\)--\(1.309^\circ\), placing SBT-Reg in the low-error, sub-second corner of Figure~\ref{fig:cortical-quantitative-gains}(d). For spherical-cap masks with radii from \(50^\circ\) to \(80^\circ\), SBT-Reg improves macro MaskDice by \(0.0394\)--\(0.0470\) over S3Reg.

Figures~\ref{fig:cortical-irregular-gallery} and~\ref{fig:cortical-complete-caps-gallery} compare native DKT31 parcellations and magnified close-ups on representative MMRR-21 test hemispheres across irregular masks (\(41\%\) concave, \(41\%\) ribbon, and \(18\%\) multifocal in Figure~\ref{fig:cortical-irregular-gallery}) and across an unmasked cortex together with \(65^\circ\) and \(80^\circ\) spherical caps (Figure~\ref{fig:cortical-complete-caps-gallery}). Because Direct Graph U-Net classifies vertices directly from masked inputs without an explicit spherical bijection, it provides neither spherical correspondence nor sulcal curves, and  zeroed features inside \(\Omega_{\mathrm{mask}}\) lead to local boundary shifts and distorted parcel shapes in the close-ups. Under large irregular masks and wide spherical caps where local feature guidance is absent, Spherical Demons, newMSM, and S3Reg exhibit obvious boundary drift across adjacent gyri and sulci. In contrast, SBT-Reg more closely follows the manual DKT31 reference boundaries on both the unmasked cortex and the masked regions across all mask geometries.

\section{Conclusion}
\label{sec:conclusion}

We introduced the spherical Beltrami tensor (SBT), a two-chart representation for spherical quasiconformal distortion that replaces overlap compatibility by conformal welding, establishing a bijection between weldable SBT classes and spherical QC homeomorphisms modulo M\"obius post-composition together with welding-based reconstruction algorithms under three-point normalization and multiple soft landmarks. Leveraging the equivalence between admissible SBTs and normalized spherical mappings, we applied this framework to cosine--Fourier map compression with theoretical error bounds and to cortical surface registration under complete or partially missing geometry. Across synthetic and multi-cohort cortical benchmarks, our approach achieves fold-free reconstructions across all tasks and improves compression fidelity, registration speed, and anatomical transfer accuracy over existing baselines. Future work includes extending this representation to closed surfaces of higher genus and incorporating end-to-end differentiable welding solvers into geometric learning pipelines.

\section*{Acknowledgments}
Data used in this article were obtained from publicly available, de-identified neuroimaging repositories collected with institutional review board approval and informed consent: the Alzheimer's Disease Neuroimaging Initiative (ADNI; \url{https://adni.loni.usc.edu}, NIH Grant U01~AG024904), the Open Access Series of Imaging Studies (OASIS; NIH Grants P50~AG05681, P01~AG03991, P01~AG026276, R01~AG021910, P20~MH071616, and U24~RR021382), the F.~M.~Kirby Research Center Multi-Modal Reproducibility Resource (MMRR; NIH Grant P41~RR015241), and Mindboggle-101 (NIH Grant R01~MH084029). Implementation code is available from the corresponding author upon reasonable request.

\section*{Disclosure on AI use}
All mathematical formulations, theorems, and core proofs were developed by the authors. Generative AI tools were used for language polishing, simplifying the proof of Theorem~\ref{thm:uniform-spectral-beltrami-approximation}, Python/MATLAB algorithm acceleration, and plotting scripts; no data, experimental results, or citations were AI-generated, and all code, proofs, and numbers were independently verified by the authors, who assume full responsibility for all content.

\FloatBarrier
\bibliographystyle{siamplain}
\bibliography{references}

\end{document}